\documentclass{article}

\usepackage{microtype}
\usepackage{graphicx}
\usepackage{booktabs}
\usepackage{hyperref}
\usepackage[T1]{fontenc}

\usepackage[preprint]{icml2026}

\usepackage[utf8]{inputenc}
\usepackage[T1]{fontenc}
\usepackage{microtype}
\usepackage{amsmath,amssymb}
\usepackage{booktabs}
\usepackage{array}
\usepackage{tabularx}
\usepackage{longtable}
\usepackage{graphicx}
\usepackage{xcolor}
\usepackage{listings}
\usepackage{caption}
\usepackage{enumitem}
\usepackage{xspace}
\usepackage{pifont}
\usepackage{stfloats}%
\usepackage{tikz}
\usetikzlibrary{arrows.meta,calc}
\usepackage{pgfplots}
\pgfplotsset{compat=1.18}

\definecolor{plblue}{rgb}{0.10,0.31,0.55}
\definecolor{plorange}{rgb}{0.70,0.33,0.12}
\definecolor{plgray}{rgb}{0.60,0.65,0.71}
\definecolor{plgreen}{rgb}{0.20,0.50,0.30}
\definecolor{plpurple}{rgb}{0.45,0.22,0.55}
\hypersetup{breaklinks,colorlinks,allcolors=plblue}
\expandafter\def\expandafter\UrlBreaks\expandafter{\UrlBreaks\do\a\do\b\do\c\do\d\do\e\do\f\do\g\do\h\do\i\do\j\do\k\do\l\do\m\do\n\do\o\do\p\do\q\do\r\do\s\do\t\do\u\do\v\do\w\do\x\do\y\do\z\do\A\do\B\do\C\do\D\do\E\do\F\do\G\do\H\do\I\do\J\do\K\do\L\do\M\do\N\do\O\do\P\do\Q\do\R\do\S\do\T\do\U\do\V\do\W\do\X\do\Y\do\Z\do\0\do\1\do\2\do\3\do\4\do\5\do\6\do\7\do\8\do\9\do\-\do\_}

\newcommand{\Thes}[1]{}
\newcommand{\sys}{PLeanius\xspace}
\newcommand{\pysem}{PySem\xspace}

\newcommand{\code}[1]{\texttt{\small #1}}

\setlist{itemsep=0.15em,topsep=0.3em}
\newcolumntype{L}[1]{>{\raggedright\arraybackslash}p{#1}}

\lstdefinestyle{base}{
  basicstyle=\ttfamily\footnotesize,
  columns=fullflexible,
  keepspaces=true,
  showstringspaces=false,
  breaklines=true,
  breakatwhitespace=true,
  breakindent=1.2em,
  postbreak=\mbox{\textcolor{gray}{$\hookrightarrow$}\space},
  frame=lines,
  framerule=0.3pt,
  rulecolor=\color{gray!60},
  xleftmargin=0.6em,
  aboveskip=0.6em,
  belowskip=0.6em,
  extendedchars=true,
  inputencoding=utf8,
  literate=
    {→}{{$\to$}}1 {←}{{$\leftarrow$}}1 {↦}{{$\mapsto$}}1 {⇒}{{$\Rightarrow$}}1 {↔}{{$\leftrightarrow$}}1
    {∀}{{$\forall$}}1 {∃}{{$\exists$}}1 {∈}{{$\in$}}1 {∉}{{$\notin$}}1 {⊆}{{$\subseteq$}}1
    {≤}{{$\le$}}1 {≥}{{$\ge$}}1 {≠}{{$\ne$}}1 {≈}{{$\approx$}}1 {∧}{{$\wedge$}}1 {∨}{{$\vee$}}1
    {¬}{{$\neg$}}1 {×}{{$\times$}}1 {·}{{$\cdot$}}1 {∘}{{$\circ$}}1 {⟨}{{$\langle$}}1 {⟩}{{$\rangle$}}1
    {α}{{$\alpha$}}1 {β}{{$\beta$}}1 {γ}{{$\gamma$}}1 {δ}{{$\delta$}}1 {σ}{{$\sigma$}}1 {ω}{{$\omega$}}1
    {τ}{{$\tau$}}1 {λ}{{$\lambda$}}1 {Σ}{{$\Sigma$}}1 {ℝ}{{$\mathbb{R}$}}1 {…}{{\ldots}}1 {–}{{--}}1 {§}{{\S}}1
    {«}{{\guillemotleft}}1 {»}{{\guillemotright}}1 {é}{{\'e}}1 {₀}{{$_0$}}1 {₁}{{$_1$}}1,
}
\lstdefinestyle{lean}{
  style=base,
  keywordstyle=\color{plblue}\bfseries,
  commentstyle=\color{gray}\itshape,
  stringstyle=\color{plorange},
  morekeywords={theorem,lemma,def,abbrev,inductive,structure,class,instance,where,namespace,open,
                do,if,then,else,fun,match,with,by,let,mut,for,in,return,deriving,Prop,Type},
  morecomment=[s]{/-}{-/},
  morecomment=[l]{--},
  morestring=[b]",
}
\lstdefinestyle{py}{
  style=base,
  language=Python,
  keywordstyle=\color{plblue}\bfseries,
  commentstyle=\color{gray}\itshape,
  stringstyle=\color{plorange},
}
\lstdefinestyle{sh}{
  style=base,
  commentstyle=\color{gray}\itshape,
  morecomment=[l]{\#},
}
\newif\ifarxiv \arxivtrue%

\def\C#1{}\def\openclaimbanner{}

\newcommand{\AstDiff}{0}
\newcommand{\AstFiles}{683}
\newcommand{\AstRefused}{219}
\newcommand{\AstSame}{464}
\newcommand{\Decisions}{12}
\newcommand{\FCases}{128{,}117}
\newcommand{\FMismatch}{0}
\newcommand{\FilesPLV}{48}
\newcommand{\FilesPLVEq}{42}
\newcommand{\FilesPySem}{54}
\newcommand{\LinesPySem}{24{,}232}
\newcommand{\MirrorEq}{928}
\newcommand{\PyCases}{47}
\newcommand{\PyCasesOf}{47}
\newcommand{\PyGate}{2}
\newcommand{\PyGateOf}{2}
\newcommand{\RunAstDate}{2026-11-18}
\newcommand{\RunFDate}{2026-11-18}
\newcommand{\RunPyDate}{2026-11-18}
\newcommand{\VZeroBuilds}{7}
\newcommand{\VZeroConstitutionS}{471}
\newcommand{\VZeroCtlErrors}{8}
\newcommand{\VZeroCtlFirst}{PLV.Containers.seqPosition}
\newcommand{\VZeroCtlLemmas}{8}
\newcommand{\VZeroCtlModules}{PLV.Eq.Containers}
\newcommand{\VZeroCtlOkTargets}{4}
\newcommand{\VZeroFails}{4}
\newcommand{\VZeroFirstPass}{5}
\newcommand{\VZeroWall}{798}

\newcommand{\RecTaken}{2026-11-30\xspace}
\newcommand{\Vlatest}{41\xspace}
\newcommand{\RecRounds}{41\xspace}
\newcommand{\RecVzeroSlow}{632\xspace}
\newcommand{\RecVlatestSlow}{21.8\xspace}
\newcommand{\RecTotalSpeedup}{29.0\xspace}
\newcommand{\RecFasterRounds}{30\xspace}
\newcommand{\RecFasterRoundsPlv}{30\xspace}
\newcommand{\RecCpyDriftPct}{3.9\xspace}
\newcommand{\RecMedianFactor}{1.01\xspace}
\newcommand{\RecMaxFactor}{3.10\xspace}
\newcommand{\RecMeanGainPct}{8.6\xspace}
\newcommand{\RecRoundMeanGainPct}{9.6\xspace}
\newcommand{\RecTopReprN}{2\xspace}
\newcommand{\RecFrameVersion}{4\xspace}
\newcommand{\RecFrameFactor}{0.98\xspace}
\newcommand{\RecFrameAB}{1.009\xspace}
\newcommand{\RecFrameLoad}{2.2\xspace}
\newcommand{\RecStepsMerged}{74\xspace}
\newcommand{\RecStepsTried}{147\xspace}
\newcommand{\RecStepsRejected}{30\xspace}
\newcommand{\RecStepsProvedOnly}{3\xspace}
\newcommand{\RecStepsMergedAfter}{2\xspace}
\newcommand{\RecForeignAttrN}{0\xspace}
\newcommand{\RecStepsOpen}{32\xspace}
\newcommand{\RecReprRounds}{10\xspace}
\newcommand{\RecVerdictsPass}{42\xspace}
\newcommand{\RecVersionsN}{42\xspace}
\newcommand{\RecLoadMin}{1.0\xspace}
\newcommand{\RecLoadMax}{5.3\xspace}
\newcommand{\RecHours}{129\xspace}
\newcommand{\RecMemFirst}{7.3\xspace}
\newcommand{\RecMemLatest}{7.5\xspace}
\newcommand{\RecCoreN}{10\xspace}
\newcommand{\RecCPython}{3.13.14\xspace}
\newcommand{\RecSuiteN}{46\xspace}
\newcommand{\RecStagedN}{12\xspace}
\newcommand{\RecSuiteCommonN}{29\xspace}
\newcommand{\RecSuiteFirstSlow}{142\xspace}
\newcommand{\RecSuiteLatestSlow}{16.6\xspace}
\newcommand{\RecSuiteSpeedup}{8.6\xspace}
\newcommand{\RecSuiteMeanGainPct}{7.7\xspace}
\newcommand{\RecSuiteFellN}{17\xspace}
\newcommand{\RecSuiteRoundsN}{29\xspace}
\newcommand{\RecRepeatPairs}{72\xspace}
\newcommand{\RecRepeatSpread}{2.4\xspace}
\newcommand{\RecCPythonSpread}{252\xspace}
\newcommand{\RecAttemptsMin}{1\xspace}
\newcommand{\RecAttemptsMedian}{2\xspace}
\newcommand{\RecAttemptsMax}{14\xspace}
\newcommand{\RecAttemptsSteps}{68\xspace}
\newcommand{\RecFrameAttempts}{14\xspace}
\newcommand{\RecCyclesN}{30\xspace}
\newcommand{\RecCertFirst}{43\xspace}
\newcommand{\RecCertLatest}{1119\xspace}
\newcommand{\RecModulesLatest}{98\xspace}
\newcommand{\RecCardsLatest}{57\xspace}
\newcommand{\RecCardStatus}{20 benchmarked, 18 theory, 7 surveyed, 5 superseded\xspace}
\newcommand{\RecStepsGainPassed}{58\xspace}
\newcommand{\RecStepsNoAB}{12\xspace}
\newcommand{\RecStepsNoABFirst}{2\xspace}
\newcommand{\RecStepsBelowN}{1\xspace}
\newcommand{\RecStepsBelowAB}{1.017\xspace}
\newcommand{\RecStepsTooling}{2\xspace}
\newcommand{\RecHost}{Linux x86\_64\xspace}
\newcommand{\RecStagedStages}{3 and 4\xspace}
\newcommand{\RecProfileSec}{10\xspace}
\newcommand{\RecAgentsMax}{10\xspace}
\newcommand{\RecControls}{62\xspace}
\newcommand{\RecControlsFailed}{62\xspace}
\newcommand{\RecStepsWithoutControl}{12\xspace}
\newcommand{\RecABRepeats}{3\xspace}
\newcommand{\RecAcceptPct}{2\xspace}
\newcommand{\RecMemItemPct}{5\xspace}
\newcommand{\RecMemTradePct}{10\xspace}
\newcommand{\RecAPyCPython}{3.13.13\xspace}
\newcommand{\RecStepsPerRoundMax}{5\xspace}
\newcommand{\RecMemMax}{7.9\xspace}
\newcommand{\RecMemRejected}{1\xspace}
\newcommand{\RecRegressBigN}{2\xspace}
\newcommand{\RecRegAProg}{\code{adv\_quadratic}\xspace}
\newcommand{\RecRegAFactor}{7.6\xspace}
\newcommand{\RecRegBProg}{\code{adv\_hash\_collide}\xspace}
\newcommand{\RecRegBFactor}{3.9\xspace}
\newcommand{\RecHeldN}{4\xspace}
\newcommand{\RecHeldSpeedup}{2.8\xspace}
\newcommand{\RecHeldSlow}{61.4\xspace}
\newcommand{\RecHeldVzeroSlow}{170\xspace}
\newcommand{\RecHeldTransferPct}{33\xspace}
\newcommand{\RecCoreSpeedupToHeld}{21.4\xspace}
\newcommand{\RecUncCoreSlow}{26.9\xspace}
\newcommand{\RecUncCorePrice}{1.06\xspace}
\newcommand{\RecUncCorePriceMin}{0.81\xspace}
\newcommand{\RecUncCorePriceMinProg}{\code{graph\_flow}\xspace}
\newcommand{\RecUncCorePriceMax}{1.40\xspace}
\newcommand{\RecUncCorePriceMaxProg}{\code{graph\_selection}\xspace}
\newcommand{\RecUncSuitePrice}{1.10\xspace}
\newcommand{\RecUncSuitePriceN}{29\xspace}
\newcommand{\RecUncSuitePriceMin}{0.07\xspace}
\newcommand{\RecUncSuitePriceMinProg}{\code{adv\_string\_search}\xspace}
\newcommand{\RecUncSuitePriceMax}{42.75\xspace}
\newcommand{\RecUncSuitePriceMaxProg}{\code{adv\_hash\_collide}\xspace}
\newcommand{\RecUncOutputsDiffer}{0\xspace}
\newcommand{\RecUncAbV}{11\xspace}
\newcommand{\RecFasterBeyondSpread}{18\xspace}
\newcommand{\RecCompiledFirstV}{21\xspace}
\newcommand{\RecAdmissionsN}{five\xspace}
\newcommand{\RecLateRounds}{12\xspace}
\newcommand{\RecLateBeyondSpread}{2\xspace}
\newcommand{\RecLateCumFactor}{1.05\xspace}
\newcommand{\RecAdoptRounds}{V9, V10, V12, V14, V15, V18, V19, V20, V33 and V35\xspace}
\newcommand{\RecCitedCardsN}{10\xspace}
\newcommand{\RecTokensUSD}{50\xspace}
\newcommand{\RecTokensModel}{Claude Opus 5.5\xspace}
\newcommand{\RecCompiledSlow}{12.6\xspace}
\newcommand{\RecCompiledOverPlv}{1.71\xspace}
\newcommand{\RecCompiledTotalSpeedup}{50.0\xspace}
\newcommand{\Platest}{4\xspace}
\newcommand{\RecSpecN}{3\xspace}
\newcommand{\RecSpecCostliestP}{3\xspace}
\newcommand{\RecSpecFirstV}{34\xspace}
\newcommand{\RecSpecLastV}{40\xspace}
\newcommand{\RecSpecFactorMin}{0.87\xspace}
\newcommand{\RecSpecFactorMax}{1.00\xspace}
\newcommand{\RecSpecSuiteN}{1730\xspace}
\newcommand{\RecSpecSuiteFirstN}{522\xspace}
\newcommand{\RecSpecUnfaithfulN}{43\xspace}
\newcommand{\RecSpecGapN}{465\xspace}
\newcommand{\RecSpecOrderN}{22\xspace}
\newcommand{\RecSpecAgreeN}{1200\xspace}
\newcommand{\RecCumLastV}{50\xspace}
\newcommand{\RecCumSpeedup}{27.6\xspace}
\newcommand{\RecCumLastSlow}{22.9\xspace}

\icmltitlerunning{Lean-Blockchain Agentic Coding: Certifying Existing Python in Lean 4}

\newcommand{\disclaimerblock}{{\footnotesize\noindent\textit{Disclaimer:} This paper was prepared for
  informational purposes by the LLM Suite group of JP~Morgan Chase and its affiliates (``JPMC'') and is not a
  product of the Research Department of JP~Morgan.
  JP~Morgan makes no representation, warranty or undertaking whatsoever and disclaims all liability for the
  completeness, accuracy or reliability of the information contained herein.
  This document is not intended as investment research or investment advice, or a recommendation, offer or
  solicitation for the purchase or sale of any security, financial instrument, financial product or service, or
  to be used in any way for evaluating the merits of participating in any transaction, and shall not constitute
  a solicitation under any jurisdiction or to any person, if such solicitation under such jurisdiction or to
  such person would be unlawful.
  \textcopyright~2026 JP~Morgan Chase \& Co. All rights reserved.\par}}

\begin{document}

\twocolumn[
\icmltitle{Lean-Blockchain Agentic Coding: Certifying Existing Python in Lean~4\\[0.2em]
\normalsize From an executable specification to fast certified interpreters, by untrusted agents}

\begin{icmlauthorlist}
  \icmlauthor{Leo Brunswic}{}
  \icmlauthor{Jinhua Wang}{}
  \icmlauthor{Prajakt Tagalpallewar}{}
  \icmlauthor{Biswa Sengupta}{}
\end{icmlauthorlist}
\vskip -0.2em
\centerline{LLM Suite, JP~Morgan Chase \& Co}
\centerline{\small\texttt{leo.brunswic@jpmorgan.com}\quad\texttt{jinhua.wang@jpmorgan.com}}
\centerline{\small\texttt{prajakt.tagalpallewar@jpmchase.com}\quad\texttt{biswa.sengupta@jpmorgan.com}}

\icmlkeywords{Lean, Python, certification, verified optimisation, language-model agents}

\vskip 0.3in
]

\makeatletter
\global\icml@noticeprintedtrue
{\let\thefootnote\relax\footnotetext{\hspace*{-\footnotesep}\Notice@String}}
\makeatother

\openclaimbanner

\begin{abstract}
\noindent
As recent results in mathematics show, Lean has become a first-class language for language-model agents,  
dramatically changing the economics of software certification, then enabling  agentic coding  as an optimisation under a constraint: agents may change the code in any way that keeps one
theorem equating it with the specification. Two challenges remain: production code is not written in
Lean, and certifying every optimised version of a growing system with evolving specifications is costly. We propose
Lean-Blockchain Agentic Coding: each version is a block that the Lean kernel accepts with the proofs of what
it changes: Re-certification stays local.
We showcase it on Python 3.13 with an executable Lean specification,  \pysem, built iteratively 
on a curriculum of programs and compared to CPython. 
Each step derives a chain of interpreters proved semantically equivalent to \pysem and benchmarked against CPython.
Each correction of \pysem is translated into a correction of the interpreters in a certified manner.
In \RecRounds{} rounds,
the certified interpreter became \RecTotalSpeedup{} times faster on a
fixed core of sorting and graph programs.
\end{abstract}

\begin{figure}[!t]\centering\begin{tikzpicture}[
  font=\sffamily\scriptsize, x=1cm, y=1cm,
  box/.style={draw=plgray, rounded corners=2pt, fill=white, align=center, inner sep=2.5pt, line width=0.6pt},
  def/.style={box, minimum height=0.66cm},
  trust/.style={box, draw=plblue, fill=plblue!7, line width=0.8pt},
  agent/.style={box, draw=plorange, fill=plorange!4, dashed, line width=0.8pt},
  note/.style={font=\sffamily\scriptsize, text=black!75, align=left, inner sep=1pt},
  title/.style={font=\sffamily\scriptsize\bfseries, inner sep=1pt},
  arr/.style={-{Stealth[length=1.6mm]}, line width=0.6pt, draw=black!70},
  arro/.style={-{Stealth[length=1.8mm]}, line width=0.7pt, draw=plorange, dashed},
  tag/.style={font=\sffamily\tiny\bfseries, text=black!65, inner sep=1pt},
  tago/.style={font=\sffamily\tiny\bfseries, text=plorange, inner sep=1pt},
  it/.style={circle, fill=plblue, inner sep=0pt, minimum size=1.6mm},
]
\node[title, anchor=west] (tl) at (0, 4.6) {(a) Locality: one equation per definition};
\node[def, trust] (run) at (3.0, 4.0) {\texttt{runProgramDetailed}\\ certificate, pinned};
\node[def] (ev) at (1.45, 3.0) {\texttt{evalExpr}\\ \_eq reused};
\node[def] (ex) at (4.55, 3.0) {\texttt{execStmt}\\ \_eq reused};
\node[def] (cf) at (0.9, 2.0) {\texttt{callFunction}\\ \_eq reused};
\node[def, agent] (gi) at (4.05, 2.0) {\texttt{getItem}\\ now a square};
\node[def, agent] (si) at (6.35, 2.0) {\texttt{setItem}\\ now a square};
\node[def, agent] (lm) at (0.9, 1.0) {\texttt{lookupInMro}\\ rewritten};
\draw[arr] (run.south -| ev) -- (ev.north);
\draw[arr] (run.south -| ex) -- (ex.north);
\draw[arr] (ex.west) -- (ev.east) node[tag, midway, above=0.5pt] (tcall) {CALLS};
\draw[arr] (ev.south -| cf) -- (cf.north);
\draw[arr] ([xshift=-0.25cm]ev.south east) -- ([xshift=0.4cm]gi.north west);
\draw[arr] ([xshift=-0.25cm]ex.south east) -- ([xshift=0.4cm]si.north west);
\draw[arr] (cf.south) -- (lm.north);
\node[note, anchor=north west] (nl) at (-0.05, 0.6)
  {\textbf{local step}: own\\ \texttt{\_eq} re-proved;\\ callers reuse theirs\\ (congruence)};
\coordinate (q) at (4.0, 0.05);
\node[box, inner sep=1.5pt] (na) at ($(q)+(0, 0.95)$) {\texttt{Array}};
\node[box, inner sep=1.5pt] (nb) at ($(q)+(2.6, 0.95)$) {\texttt{Array}};
\node[box, inner sep=1.5pt] (nc) at ($(q)+(0, 0)$) {\texttt{List}};
\node[box, inner sep=1.5pt] (nd) at ($(q)+(2.6, 0)$) {\texttt{List}};
\draw[arr] (na) -- (nb) node[tag, midway, above=0.5pt] (tf1) {$f'$ (NEW)};
\draw[arr] (nc) -- (nd) node[tag, midway, below=0.5pt] (tf0) {$f$ (PYSEM)};
\draw[arr] (na) -- (nc) node[tag, midway, left=0.5pt] (ta1) {\texttt{abs}};
\draw[arr] (nb) -- (nd) node[tag, midway, right=0.5pt] (ta2) {\texttt{abs}};
\node[font=\sffamily\scriptsize, inner sep=1pt] (eq) at ($(q)+(1.3, 0.475)$) {$\texttt{abs}\circ f' = f\circ\texttt{abs}$};
\draw[plorange, dashed, line width=0.7pt, rounded corners=3pt] (2.95, -0.62) rectangle (7.9, 2.5);
\node[note, text=plorange, anchor=south west] (nr) at (3.0, -0.6)
  {\textbf{representation change}: lists as arrays};

\node[title, anchor=west] (tr) at (0, -1.0) {(b) The reduction: minimise cost over the feasible set};
\begin{scope}[shift={(0,-6.2)}]
\draw[plgray, line width=0.6pt, rounded corners=3pt] (0, 0) rectangle (8.05, 4.95);
\node[note, anchor=south west] (nimpl) at (0.05, 0.05) {implementations};
\def\feas{plot[smooth cycle, tension=0.75] coordinates
  {(0,1.15) (0.6,2.1) (2.7,2.3) (4.8,1.95) (5.5,1.05) (4.7,0.2) (2.6,0.0) (0.6,0.3)}}
\begin{scope}[shift={(0.15,2.55)}] \fill[plblue!7] \feas; \end{scope}
\begin{scope}[shift={(2.35,0.08)}] \fill[plpurple!6] \feas; \end{scope}
\coordinate (m) at (9.0, 3.0);
\begin{scope}
  \clip (0, 0) rectangle (8.05, 4.95);
  \foreach \r in {1.2, 2.3, 3.4, 4.6, 5.9, 7.3, 8.8} \draw[plgray!75, line width=0.4pt, overlay] (m) ellipse ({1.0*\r} and {0.6*\r});
\end{scope}
\begin{scope}[shift={(0.15,2.55)}] \draw[plblue, line width=1pt] \feas; \end{scope}
\begin{scope}[shift={(2.35,0.08)}] \draw[plpurple, line width=1pt, dashed] \feas; \end{scope}
\node[note, fill=plblue!7, text=plblue, align=center] (nfeas) at (2.85, 4.24)
  {\textbf{feasible set}: the Lean kernel\\ accepts the pinned certificate};
\node[note, fill=plpurple!6, text=plpurple, align=center] (nmoved) at (5.1, 0.72)
  {\textbf{moved feasible set}:\\ after an update of the meaning};
\node[note, fill=white, align=right, anchor=north east] (ncost) at (8.0, 4.9) {contours: cost $s(V)$\\ on the fixed $B_0$};
\node[it] (v0) at (0.95, 3.5) {};
\node[it] (v1) at (1.75, 3.36) {};
\node[it] (v2) at (2.55, 3.22) {};
\node[it] (v3) at (4.05, 3.2) {};
\node[it] (vn) at (4.75, 3.15) {};
\node[note, fill=plblue!7, anchor=south] (l0) at (0.95, 3.6) {V0 = mirror};
\node[note, fill=plblue!7, anchor=south west] (ln) at (4.82, 3.22) {V$n$};
\draw[arr] (v0) -- (v1); \draw[arr] (v1) -- (v2);
\node[tag, fill=plblue!7, anchor=north] (tls) at (1.6, 3.24) {LOCAL STEPS};
\draw[arr] (v2) -- (v3) node[tag, fill=plblue!7, midway, above=3pt, align=center] (trc) {REPRESENTATION\\[-1pt] CHANGE};
\draw[arr, densely dotted] (v3) -- (vn);
\node[inner sep=0pt, text=plpurple, font=\scriptsize] (vr) at (5.05, 1.95) {$\bigstar$};
\node[note, fill=plpurple!6, anchor=east] (lr) at (4.9, 1.95) {V$n{+}1$};
\draw[-{Stealth[length=1.8mm]}, line width=0.8pt, draw=plpurple] (vn) -- (vr);
\node[tag, text=plpurple, fill=white, anchor=west] (trd) at (5.15, 2.62) {RE-DERIVATION};
\node[it] (w1) at (6.0, 1.55) {};
\node[it] (w2) at (6.85, 1.5) {};
\draw[arr] (vr) -- (w1);
\draw[arr, densely dotted] (w1) -- (w2);
\node[font=\sffamily\small\bfseries, text=plorange, inner sep=0pt] (x) at (7.3, 2.65) {$\times$};
\draw[arro] (w2) -- (x);
\node[tago, fill=white, anchor=south, align=center] (trej) at (7.3, 2.85) {PROOF\\[-1pt] REJECTED};
\node[note, fill=white, anchor=south, align=center] (nmin) at (7.3, 3.35) {lower cost,\\ not equal};
\end{scope}
\end{tikzpicture}\input{figs/descent-cap}\end{figure}
\vspace{-1.2em}
\disclaimerblock
\section{Introduction}
\label{sec:intro}

Language-model agents now produce mathematical proofs certified in Lean~4~\citep{moura2021}, as exemplified by
the recent successes of OpenAI~\citep{openai2026math} and Anthropic~\citep{anthropic2026flt}. The sophistication of
the Lean proof of the Riemann hypothesis~\citep{alpoge2026rh} suggests the potential for software
certification~\citep{klein2009sel4,leroy2009} at scale. The need for certification, beyond historical
interest~\citep{morris1984turing,floyd1967assigning,hoare1969axiomatic}, is put forward by (1) the ability of AI
agents to combine seemingly minor bugs into major breaches and privilege
escalation~\citep{metr2026hf,heelan2025o3,torvalds2026slop}; (2) the rise of agentic
coding~\citep{github2026octoverse,torvalds2026fork}, which raises concerns about AI slop and human
bottlenecks~\citep{stenberg2026bounty,becker2025metr}; and (3) leveraging mathematics at scale for
engineering~\citep{sengupta2026jpmhc,brunswic2026universality}. Errors in numerical software have lost
spacecraft~\citep{lions1996ariane,stephenson1999mco} and injured airline passengers~\citep{atsb2011qantas}, bank
supervisors treat models, which apply mathematical theories, as a source of financial loss~\citep{fed2011sr117}, and
other software errors have overdosed patients~\citep{leveson1993therac} and cost a trading firm hundreds of millions
of dollars~\citep{sec2013knight}. The UK's ARIA now funds AI-assisted proofs of production-grade software
and hardware~\citep{aria2026provesecure}. Recent work at Google~\citep{chaudhuri2026alphaproofcode}
exemplifies how agents can certify existing software, here the Signal library. Agents also make code faster in Lean
while keeping a machine-checked equivalence to the code they start from~\citep{ye2026agenticopt}, and improve a
verified compiler ported to Lean while keeping its end-to-end theorem~\citep{wang2026compcert4lean}.

Meanwhile, agentic coding led to a dramatic change in software development practices,
with AI agents able to generate and modify code autonomously, at a speed and scale beyond human capabilities.
Yet, human developers continue endorsing responsability for the production code leading 
to a human bottleneck.  
The case of production libraries is telling, as it requires frequent updates and adaptations
to evolving requirements, bug fixes, and performance improvements, all while ensuring correctness, reliability and safety.
The workload on developers and maintainers is growing together not only with traditionnal aspects
(code base size, complexity, vulnerabilities, dependencies, scale of service, security rules, ...) 
but also with AI-driven code generation and vulnerability discovery.  
Code certification although a known practice to ensure that software maintains its intended properties and correctness, 
requires formal proofs to establish and maintain the correctness of the software. 
The evolution of AI Lean capabilities is dramatatically changing the economics of certification. 

In fact, given specifications of a software system, implementation and maintenance becomes a problem of optimization 
under constraints: Optimization of performance score (ressource usage, latency, execution time, etc.) while satisfying correctness say of functionalities and safety requirements. 

We raise two further concerns:
\begin{enumerate}[label=(\alph*),leftmargin=1.6em]
\item the ability to continuously improve an existing piece of software while maintaining guarantees and keeping
  certification costs and velocity under control: certifying every version of a growing system directly is costly
  to keep current and brittle~\citep{qedatlarge,sel4tocs14,viola25quotient}, and AlphaProof Code verifies one
  pinned binary, leaving the equivalence of later releases to future work~\citep{chaudhuri2026alphaproofcode};
\item the ability to continue using and improving existing code bases, with the extra level of trust provided by
  certificates.
\item The ability to iterate upon specifications and adapt code and certificates accordingly.
\end{enumerate}

To adress these concerns, we propose a framework that keeps certification local to allow cheap relative certification from one version of a system to the next, and
traceability of the certificate so that a change in specification can be propagated and verified efficiently. 
Motivated by Python production code, we examplify the method by building a certified interpreter of a subset of Python~3.13 in Lean.

\paragraph{Contributions and status.}
\begin{enumerate}[leftmargin=1.6em]
\item \textbf{The meaning} (Section~\ref{sec:pysem}; built). \pysem, an executable specification of a subset of Python~3.13
  (other constructs are refused) in Lean that cites the Language Reference definition by definition and consults CPython only through recorded
  decisions; its agreement with CPython is a named assumption, A-Py.
\item \textbf{The reduction} (Section~\ref{sec:approach}; built). One pinned equality between an implementation and
  \pysem, proofs below it made local by congruence, and a generated copy of \pysem that is certified from the start:
  certification becomes minimising run time over the implementations that keep the equality, against a language's
  meaning rather than an earlier program~\citep{ye2026agenticopt}.
\item \textbf{The loop} (Section~\ref{sec:loop}; built and running) \textbf{and the method it instantiates}. Untrusted language-model agents propose changes
  to disjoint definitions in parallel, ranked by a profile; the Lean kernel on a build service accepts or rejects
  them, and rejects a planted wrong variant of a definition.
\item \textbf{A meaning that moves} (Sections~\ref{sec:pysem} and~\ref{sec:evolve}; built). An
  adversarial curriculum seeks counterexamples to A-Py on a growing test suite, and updates, each change with its
  CPython probe and a recorded decision, make the \pysem versions $P_1$, the original, to $P_{\Platest}$; on each update the derivation's spec lane re-derives the chain and certifies its next version against the
  new \pysem, while earlier versions stay certified against theirs.
\item \textbf{The record} (Section~\ref{sec:results}). The certified
  implementations produced, certified compiled programs (certifying compilation), their speed against CPython, which changes paid, and the effort in build attempts and
  estimated model tokens.
\item \textbf{Trust and outlook} (Section~\ref{sec:outlook}; trusted base named, libraries a design). What the
  certificate guarantees and what stays trusted; a library of results proved (checked by the Lean kernel) for larger
  changes, with research cards of which derivation steps cite \RecCitedCardsN{}; the rest of the production stack,
  libraries such as PyTorch that run compiled code, would follow
  the same pattern.
\end{enumerate}

\begin{figure*}[b]\centering\begin{tikzpicture}[
  font=\sffamily\scriptsize, x=1cm, y=1cm,
  box/.style={draw=plgray, rounded corners=2pt, fill=white, align=center, inner sep=3pt, line width=0.6pt},
  trust/.style={box, draw=plblue, fill=plblue!7, line width=0.8pt},
  agent/.style={box, draw=plorange, fill=plorange!4, dashed, line width=0.8pt},
  data/.style={box, fill=plgray!12},
  meta/.style={draw=plblue, fill=plblue!3, dashed, rounded corners=3pt, line width=0.8pt},
  pver/.style={trust, minimum width=1.52cm, minimum height=0.42cm, inner sep=1.5pt},
  proc/.style={box, minimum height=2.0cm},
  lane/.style={box, minimum width=1.84cm, text width=1.7cm, minimum height=1.5cm, inner sep=2pt},
  chip/.style={box, fill=plgray!12, minimum height=0.42cm, inner sep=2pt},
  rchip/.style={chip, draw=plpurple, fill=plpurple!8, line width=0.8pt},
  role/.style={font=\sffamily\tiny\bfseries, text=white, fill=#1, rounded corners=1pt, inner sep=1.2pt},
  arr/.style={-{Stealth[length=1.8mm]}, line width=0.6pt, draw=black!70},
  arro/.style={-{Stealth[length=1.8mm]}, line width=0.7pt, draw=plorange, dashed},
  arrp/.style={-{Stealth[length=1.8mm]}, line width=0.7pt, draw=plpurple, dashed},
  arrps/.style={-{Stealth[length=1.8mm]}, line width=0.7pt, draw=plpurple},
  tag/.style={font=\sffamily\tiny\bfseries, text=black!65, inner sep=1pt},
  tago/.style={font=\sffamily\tiny\bfseries, text=plorange, inner sep=1pt},
  tagp/.style={font=\sffamily\tiny\bfseries, text=plpurple, inner sep=1pt},
]
\node[data, minimum width=4.95cm, minimum height=2.6cm] (intent) at (2.475, 8.04) {};
\node[box, minimum width=2.25cm, text width=2.05cm, minimum height=2.4cm] (lref) at (1.2, 8.04)
  {\textbf{Python Language Reference}\\[2pt] the prose that defines Python 3.13};
\node[box, minimum width=2.4cm, text width=2.2cm, minimum height=2.4cm] (cpy) at (3.7, 8.04)
  {\textbf{CPython}\\[2pt] decides where the prose is silent (recorded); oracle of what a program prints};

\node[meta, minimum width=4.6cm, minimum height=2.71cm] (pysem) at (2.3, 4.435) {};
\node[anchor=north west, inner sep=1pt] (ptitle) at (0.12, 5.72) {\textbf{\small PySem}};
\node[anchor=north west, align=left, text width=2.55cm, inner sep=1pt] (pdesc) at (0.12, 5.3)
  {executable specification in Lean of a subset of Python 3.13, refusing other constructs};
\node[pver] (pk) at (3.75, 5.02) {$\boldsymbol{P_k}$};
\node[inner sep=0pt, font=\footnotesize] (pdots) at (3.75, 4.5) {$\vdots$};
\node[pver] (p2) at (3.75, 3.98) {$\boldsymbol{P_2}$};
\node[pver] (p1) at (3.75, 3.43) {$\boldsymbol{P_1}$ original};
\coordinate (xc) at (1.5, 0);
\draw[arr] (intent.south -| xc) -- (pysem.north -| xc) node[tag, midway, left=1pt] (tcite) {CITED};
\coordinate (xa) at (2.8, 0);
\draw[{Stealth[length=1.8mm]}-{Stealth[length=1.8mm]}, line width=0.6pt, draw=black!70, dashed]
  (pysem.north -| xa) -- (cpy.south -| xa) node[tag, midway, left=1pt, align=right] (tapy) {A-PY:\\ TESTED};

\node[agent, minimum width=11.4cm, minimum height=2.6cm] (agents) at (11.1, 8.04) {};
\node[anchor=north west, inner sep=1pt] (atitle) at (5.5, 9.26)
  {\textbf{Untrusted agents} (language models) propose; the Lean kernel can veto};
\node[proc, minimum width=2.75cm, text width=2.55cm] (cur) at (6.875, 7.82)
  {\textbf{Curriculum} (Fig.~\ref{fig:curriculum})\\ grows $B(n)$; finds where \pysem and CPython disagree};
\node[proc, minimum width=3.9cm] (der) at (11.0, 7.82) {};
\node[anchor=north, inner sep=1pt] (dtitle) at (11.0, 8.79) {\textbf{Derivation} (Fig.~\ref{fig:loop})};
\node[lane] (speed) at (10.03, 7.6) {\textbf{speed lane}\\ rounds of steps with their proofs};
\node[lane, draw=plpurple, fill=plpurple!6, line width=0.8pt] (spec) at (11.97, 7.6)
  {\textbf{\color{plpurple}spec lane}\\ re-derivation per new $P_k$, lands first};
\node[proc, minimum width=2.6cm, text width=2.4cm] (res) at (15.4, 7.82)
  {\textbf{Research} (Fig.~\ref{fig:research})\\ a theory library, checked by the Lean kernel, and cards};
\draw[arr] (cur.east) -- (der.west) node[tag, midway, above=1pt] (tbn) {$B(n)$};
\draw[arr] ([yshift=0.3cm]res.west) -- ([yshift=0.3cm]der.east) node[tag, midway, above=1pt] (tcards) {CARDS};
\draw[arr] ([yshift=-0.3cm]der.east) -- ([yshift=-0.3cm]res.west) node[tag, inner sep=0pt, midway, below=2pt] (trec) {RECORD};

\draw[arro] ([yshift=-0.5cm]cur.west) -- ++(-0.33, 0) |- ([yshift=1.075cm]pysem.east);
\node[tago, anchor=north east, align=right] (tupd) at (5.07, 6.66)
  {\textbf{UPDATE}\\ \textmd{CPython probe,}\\ \textmd{Decision, review}};

\node[box, minimum width=11.5cm, minimum height=2.71cm] (impl) at (11.05, 4.435) {};
\node[anchor=north, inner sep=1pt] (ititle) at (11.05, 5.72)
  {\textbf{\small Implementations}, each certified against the \pysem of its own commit};
\node[chip, minimum width=2.0cm] (v0) at (6.4, 3.43) {\textbf{V0} mirror of $P_1$};
\node[chip, minimum width=0.75cm] (v1) at (8.15, 3.43) {\textbf{V1}};
\node[inner sep=1pt] (vd1) at (9.05, 3.43) {\dots};
\node[rchip, minimum width=0.95cm] (vn2) at (10.3, 3.98) {\textbf{V$n_2$}\,{\color{plpurple}$\star$}};
\node[inner sep=1pt] (vd2) at (11.25, 3.98) {\dots};
\node[rchip, minimum width=0.95cm] (vnk) at (12.0, 5.02) {\textbf{V$n_k$}\,{\color{plpurple}$\star$}};
\node[inner sep=1pt] (vd3) at (12.85, 5.02) {\dots};

\draw[arr] (v0) -- (v1);
\draw[arr] (v1) -- (vd1);
\draw[arrps] (vd1.east) -| (vn2.south);
\draw[arr] (vn2) -- (vd2);
\draw[arrps] (vd2.east) -| (vnk.south);
\draw[arr] (vnk) -- (vd3);

\draw[arr] (p1.east) -- (v0.west);
\draw[arr] (p2.east) -- (vn2.west);
\draw[arr] (pk.east) -- (vnk.west);
\coordinate (xv) at (8.1, 0);
\draw[arr] (impl.north -| xv) -- (cur.south -| xv) node[tag, midway, right=1pt] (tclosed) {V$n$, CLOSED};
\draw[arro] (speed.south) -- (impl.north -| speed.south) node[tago, midway, right=1pt, align=left] (tstep)
  {STEPS +\\ PROOFS};
\draw[arrp] (spec.south) -- (impl.north -| spec.south) node[tagp, midway, right=1pt] (tred) {RE-DERIVATION};

\node[trust, minimum width=8.9cm, text width=8.7cm, minimum height=1.2cm] (cert) at (4.45, 2.13)
  {\textbf{Certificate} \texttt{PLV.runProgramDetailed\_eq}, statement pinned: every V$n$ and the \pysem of its own
   commit are equal functions\\ \texttt{@PLV.runProgramDetailed = @PySem.runProgramDetailed}};
\coordinate (xp) at (2.3, 0);
\draw[arr] (cert.north -| xp) -- (pysem.south -| xp) node[tag, midway, right=1pt] (tmeans) {MEANING};
\coordinate (xi) at (7.75, 0);
\draw[arr] (cert.north -| xi) -- (impl.south -| xi) node[tag, midway, left=1pt] (tbinds) {BINDS EVERY V$n$};

\node[trust, minimum width=16.8cm, text width=16.5cm, minimum height=1.2cm] (base) at (8.4, 0.6)
  {\textbf{Trusted base}: certificate: the Lean kernel and its axioms; binary: Lean's compiler and runtime, A-F64;
   agreement with CPython: A-AST (our Lean parser), A-Py; the agents' ban on extern code; the owner agent's review
   of every change to a trusted path (\pysem: CPython evidence or a recorded decision); build service, harness, the
   driver of \texttt{plv}, the machine};
\node[trust, minimum width=6.55cm, text width=6.35cm, minimum height=1.2cm] (bs) at (13.525, 2.13)
  {\textbf{Build service}, out of the agents' reach: the Lean kernel checks every step and the pinned theorem and
   can veto each merge};
\coordinate (xr) at (6.0, 0);
\draw[arr] (cert.south -| xr) -- (base.north -| xr) node[tag, midway, right=1pt] (trests) {RESTS ON};
\draw[arr] (cert.east) -- (bs.west) node[tag, midway, above=1pt, align=center] (tcheck) {CHECKED\\ ON};

\node[role=plblue, anchor=south west] (rmean) at (pysem.north west) {MEANING};
\node[role=plorange, anchor=south east] (rprop) at (agents.north east) {PROPOSE};
\node[role=plblue, anchor=south west] (rcon) at (cert.north west) {CONSTRAINT};
\node[role=plgray!80!black, anchor=south west] (rint) at (intent.north west) {INTENT, FIXED BY PEOPLE};
\end{tikzpicture}\input{figs/overview-cap}\end{figure*}

\paragraph{Lean, specification, certificate.} We work in Lean~4, a proof assistant whose
definitions also compile and run as programs. Every proof is accepted or rejected by \emph{the Lean kernel}, the
small type checker of Lean and the only judge of our guarantees. A \emph{specification}, in this paper, is an
executable Lean definition of what a program means, not a type signature, a pre- and postcondition or a test
suite. Ours is \pysem (Section~\ref{sec:pysem}), and it is not frozen: it moves by updates, each evidenced
against CPython. A \emph{certificate} is a Lean theorem,
accepted by the Lean kernel, stating that an implementation gives the same output as the specification: an
interpreter for every program, a compiled program (Section~\ref{sec:results}) for its own, at every fuel;
Section~\ref{sec:approach} sharpens ``the same output'' to an equality of functions. We call an
implementation \emph{certified} when it has a certificate, and from here on use the word for nothing else.

\paragraph{The move.} Because the specification is executable, it is itself the first implementation: slow, and
equal to the specification by construction. Speed is then sought by a \emph{derivation}, a loop that derives
each implementation from the previous one by steps, each with its proof, and only among implementations that keep
one fixed theorem, the certificate. Its statement is \emph{pinned}: a hash fixes its text and the build
re-checks it at every merge, so no change to an implementation can weaken it short of a hash collision.
The pin fixes the statement, not \pysem: \pysem moves only by updates evidenced against CPython
(Section~\ref{sec:pysem}), and each version is certified against the \pysem of its own commit
(Section~\ref{sec:approach}). A faster implementation supplies a proof, never a new guarantee;
Section~\ref{sec:approach} shows that the proofs are local and states the optimisation problem.
This is our answer to concern (a): a step, one change proposed by an agent, proves only the equations, or the
commuting squares, of the definitions it changes, against the definitions they replace or their counterparts in
\pysem; the definitions that depend on them follow by congruence (equal parts give equal wholes,
Section~\ref{sec:approach}), re-checked by the Lean kernel, up to the one pinned statement against \pysem.
The statement is direct, against \pysem itself; its proof is incremental, also when \pysem moves, since then only
the definitions that depend on an amended one are re-proved (Section~\ref{sec:evolve}). That
incremental proofs cost less than proving each version from scratch is our argument, not a measurement.
This loop instantiates the method of our title, \emph{Lean-Blockchain Agentic Coding}: untrusted agents propose steps, and the Lean kernel accepts each version only with its proof of the pinned statement; Section~\ref{sec:loop}
states the method and Section~\ref{sec:outlook} where the analogy stops.

Figure~\ref{fig:overview} places the pieces: the Language Reference and CPython on the left as the intent; \pysem
making it executable, drawn as its versions, each with the segment of the chain{} certified against
it; the curriculum's arrow into \pysem, an update with its CPython probe, recorded decision and review; and the
three iterative processes that propose, measure and prepare changes. Every change to an implementation,
and every theorem, is checked by the Lean kernel.

\section{The meaning: \pysem}
\label{sec:pysem}

The meaning \sys certifies against is \pysem, an executable Lean specification written from the Python~3.13
Language Reference~\citep{pyref313} and citing it definition by definition, with CPython consulted only through
recorded decisions. Such a meaning must be read against the prose and must run: a semantics on paper does
not run, and CPython as the meaning would make every accident of its implementation part of the
language. A Lean definition does both. It can also be wrong, and every certificate binds to it, so
\pysem's agreement with CPython is attacked, not assumed: an adversarial curriculum seeks counterexamples on a growing
test suite, and updates, each with its CPython evidence and reviewed before it lands, fix them in new \pysem
versions.

\begin{figure*}[t]\centering\begin{tikzpicture}[
  font=\sffamily\scriptsize, x=1cm, y=1cm,
  box/.style={draw=plgray, rounded corners=2pt, fill=white, align=center, inner sep=3pt},
  src/.style={box, fill=plgray!12, minimum width=3.1cm, text width=2.9cm, minimum height=0.62cm},
  mem/.style={box, draw=plblue, fill=plblue!7, line width=0.8pt},
  band/.style={box, draw=plblue, fill=plblue!12, minimum width=6.95cm, text width=6.75cm, inner sep=2pt,
    minimum height=0.46cm},
  band2/.style={band, minimum height=0.76cm},
  lay/.style={text=black!50, inner sep=1pt},
  cpy/.style={box, draw=plgray, text=black!50, minimum width=2.0cm, text width=1.8cm, minimum height=0.76cm},
  arr/.style={-{Stealth[length=1.8mm]}, line width=0.6pt, draw=black!70},
  arrb/.style={-{Stealth[length=1.4mm]}, line width=0.6pt, draw=black!70},
  arrg/.style={-{Stealth[length=1.6mm]}, line width=0.5pt, draw=plgray},
  tag/.style={font=\sffamily\tiny\bfseries, text=black!65},
]
\coordinate (pw) at (3.9, 0);
\draw[plblue, line width=1pt, rounded corners=3pt, fill=plblue!3] (3.9, 0.95) rectangle (11.4, 8.55);
\node[font=\sffamily\scriptsize\bfseries, text=plblue, inner sep=1pt] (ttl) at (7.65, 8.29)
  {PySem: the trusted meaning, in layers};
\node[text=black!60, inner sep=1pt] (ver) at (7.65, 7.9) {$P_{\Platest}$; $P_1$ the original};
\node[band2] (b0) at (7.8, 1.50) {\texttt{Core}: values, heap, open recursion\ \ \ \texttt{Decisions}\\
  \texttt{UnicodeData}\ \ \texttt{UnicodePrintable}: generated tables};
\node[band] (b1) at (7.8, 2.37) {\texttt{Numbers}: int, bool, float\ \ \ \texttt{Scope}: naming, binding};
\node[band] (b2) at (7.8, 3.09) {\texttt{Repr}: repr, str\ \ \ \texttt{Frames}: namespaces, functions};
\node[band2] (b3) at (7.8, 3.96) {\texttt{DataModel}: classes, descriptors, attributes, truth\\
  \texttt{Stmt}: assignment, \texttt{with}, \texttt{match}, loops, \texttt{try}, modules};
\node[band] (b4) at (7.8, 4.83) {\texttt{Expr}: operators, displays, calls};
\node[band2] (b5) at (7.8, 5.70) {\texttt{Builtins}: functions, constructors, str, \texttt{format}\\
  \texttt{Gen}: generators, run step by step on a machine};
\node[band] (b6) at (7.8, 6.57) {\texttt{Containers}: sequences, mappings, sets, iterators};
\node[band] (b7) at (7.8, 7.29) {\texttt{Run}: the interpreter assembled};
\foreach \i in {0,...,7}
  \node[lay] (l\i) at ([xshift=2.2mm]pw |- b\i) {\i};
\foreach \i [evaluate=\i as \j using int(\i+1)] in {0,...,6}
  \draw[arrb] (b\j.south) -- (b\i.north);

\node[mem, inner sep=2pt] (ast) at (5.95, 0.35) {\texttt{PLeanius.Syntax.AST}\\ syntax tree};
\node[mem, inner sep=2pt] (dec) at (9.55, 0.35) {\texttt{PLeanius.Gov.Decision}\\ recorded decisions};
\draw[arr] (ast.north) -- (ast.north |- b0.south);
\draw[arr] (dec.north) -- (dec.north |- b0.south);

\node[src] (lr) at (1.5, 4.4) {\textbf{Language Reference}\\ Python 3.13};
\node[src] (lib) at (1.5, 6.13) {\textbf{Library reference}\\ the built-ins};
\node[src] (asdl) at (1.5, 0.35) {\textbf{Syntax-tree grammar}\\ ASDL of \texttt{ast}};
\draw[arr] (lr.east) -- (lr.east -| pw) node[tag, midway, above] (tlr) {\S};
\draw[arr] (lib.east) -- (lib.east -| pw) node[tag, midway, above] (tlib) {lib:};
\draw[arr] (asdl.east) -- (ast.west) node[tag, midway, above] (tasdl) {asdl:};
\node[text=black!60, text width=2.9cm, align=left] (cite) at (1.5, 2.4)
  {each public definition cites its source in its docstring};

\draw[plgray, line width=0.8pt, rounded corners=3pt, fill=plgray!8] (11.8, 2.6) rectangle (16.7, 5.9);
\node[text=black!60, align=center, text width=4.4cm, inner sep=1pt] (cpt) at (14.25, 5.28)
  {\textbf{CPython 3.13}\\ reference of observables,\\ not of structure};
\node[cpy] (par) at (13.0, 4.3) {parser};
\node[cpy] (cmp) at (15.5, 4.3) {bytecode\\ compiler};
\node[cpy] (ev) at (15.5, 3.2) {evaluation\\ loop};
\node[cpy] (om) at (13.0, 3.2) {object model,\\ refcounting};
\draw[arrg] (par) -- (cmp);
\draw[arrg] (cmp) -- (ev);
\draw[arrg, {Stealth[length=1.6mm]}-{Stealth[length=1.6mm]}] (ev) -- (om);

\node[box, minimum width=4.9cm, text width=4.7cm] (obs) at (14.25, 7.29)
  {\textbf{Observables}: standard output, how the run ends, the last line of a traceback;
   A-Py: tests compare them};
\draw[arr] (b7.east) -- (b7.east -| obs.west);
\draw[arr] (14.25, 5.9) -- (obs.south);
\draw[arr] (16.2, 2.6) |- (dec.east) node[tag, pos=0.75, above] (tsil) {WHERE THE PROSE IS SILENT};
\end{tikzpicture}\input{figs/pysem-cap}\end{figure*}

\paragraph{Layers and sources.} \pysem's \LinesPySem{} lines of Lean in \FilesPySem{} files
form layers, each importing only those below it, from the syntax tree through values, operations and statements up
to \code{Run}, the interpreter (Figure~\ref{fig:pysem}). From outside, \pysem imports only the syntax tree
and the decision record, and every public definition cites its source; the build checks both. The tree
comes from \sys's parser, written in Lean, which reads the program and the modules it imports (Python~3.13's grammar
without the type parameters and type aliases of PEP~695); CPython never runs the program. That this parser
builds the tree CPython's parser builds is an \emph{assumption}, A-AST: a named claim the guarantee relies on, tested
by recorded runs, not proved, and not an axiom of Lean.

\paragraph{Silent and open points.} Where the Reference is silent, \pysem follows CPython in a \emph{recorded
decision}: a Lean record of the topic, the passage, the choice and the supporting CPython run, cited by its id where
used (\Decisions{} at the level of the language); \code{D-observable}, for example, takes from CPython what a
run shows (below). What the Reference leaves to the implementation is kept as an \emph{implementation-defined
setting} (identity of equal immutable values, set order, the recursion limit, \code{id} and hash), all in one record
\code{ImplChoices}, passed explicitly to every run.

\paragraph{The run function.} Lean accepts a recursive definition only as a \emph{total function}, one that returns
on every input (general recursion needs a decreasing measure); an interpreter of Python has none, since programs may
loop forever. \pysem therefore takes \emph{fuel}, a natural number (not a cost, nor Python's recursion limit):
\code{interp choices (n+1)} is built from \code{interp choices n}, \code{interp choices 0} stops, and the loops
inside a rule are bounded by the same fuel. The top function is
\begin{lstlisting}
def runProgramDetailed (choices : ImplChoices) (fuel : Nat) (main : Module)
    (sources : List (String × Module)) : Observable × String
\end{lstlisting}
It runs \code{main} as \code{\_\_main\_\_}, with \code{sources} importable, and returns the run's
\emph{observable}: what the program printed, how it ended (normally, by an uncaught exception named by its class,
out of fuel, or refused for a construct outside the subset \pysem covers) and the last line of the traceback of an
uncaught exception.

\paragraph{A-Py under attack.} The \emph{curriculum}, an iterative process beside the derivation, owns \pysem and its
\emph{test suite}: Python programs, tests adapted from CPython's own tests among them, each run under \pysem and under
CPython and compared on what it prints, how it ends and the last line of its traceback. On fidelity
its role is adversarial: it seeks counterexamples to A-Py, and it does not attack the certificate, which
the Lean kernel decides. Its second role, on cost, comes with the benchmark suite in
Section~\ref{sec:loop}. A program on which \pysem and CPython disagree is a \emph{finding}, of one of three
classes: \emph{unfaithful}, where \pysem's rule differs from CPython's; a \emph{gap}, a construct \pysem refuses and
CPython runs; or an \emph{allowed difference}, a difference the Reference allows, such as an order, which is recorded
and never amended. Every open
finding carries its class in a file under version control, so a fixed finding fails the run until its record goes. The certified implementation \code{plv} must agree with \pysem on every program of the test suite: a
disagreement would contradict its certificate or the trusted compiler, Lean's compiler and runtime
(Section~\ref{sec:outlook}).

\paragraph{Updates and \pysem versions.} Findings are fixed by \emph{updates} of \pysem, in batches: the findings of
a batch are split into areas of disjoint files, worked on in parallel (Appendix~\ref{app:loop}), and each amendment
cites its Reference section and carries a recorded decision and a \emph{CPython probe}, a program that fails under
the old \pysem and passes under the new. A reverted amendment makes its probe fail again. The owner agent, the
orchestrating session and the one agent in the trusted base, reviews every update in full before it lands; why a
wrong review cannot break a certificate is told in Section~\ref{sec:outlook}. \pysem is therefore versioned: the
\emph{\pysem version} $P_1$ is the original{} and{} the update of $P_k$ produces $P_{k+1}$.

The meaning moves only by updates, each evidenced against CPython and reviewed: in the overview of
Figure~\ref{fig:overview}, the curriculum's arrow into \pysem. Section~\ref{sec:approach} certifies implementations
against \pysem; Section~\ref{sec:evolve} shows how the certified chain follows each update.

\section{Certification as optimisation}
\label{sec:approach}

Lean pins one end-to-end equation between an implementation and \pysem, and congruence keeps every proof below it
local to the definitions a change touches. A generated mirror of \pysem satisfies the equation from the
start, so certification becomes optimisation of an interpreter against the language's meaning: the minimisation of
cost over the implementations that keep the equation, one pinned theorem for every program, every iterate of the
running chain certified.

\paragraph{The principle.} Suppose the guarantee is one fixed equation between two functions, and proofs compose by
\emph{congruence}: equals substituted for equals give equals, so if every function that $f$ calls is replaced by an
equal function, the new $f$ is equal to the old. Then changing the code of $f$ costs a proof about $f$ alone; its
callers and the fixed equation at the top keep their proofs. The rest of this section builds that situation for
\pysem.

\paragraph{Implementations, the mirror, versions.} An \emph{implementation} is a set of Lean definitions together
with the native code Lean's compiler produces from them, its compiled code: what runs and what is timed. Two
implementations may compute the same function and still differ as programs, in their data, their algorithms and
their speed. \pysem is executable, so it is the first implementation. A generator copies every definition
\code{PySem.f} of \pysem into a definition \code{PLV.f} of the namespace \code{PLV}, renaming the references to
copied definitions; this copy, the \emph{mirror}, computes on \pysem's own types. For each definition it states the
equation
\[
  \code{PLV.f\_eq : @PLV.f = @PySem.f},
\]
an \emph{equality} of Lean functions: the two agree on every input (function extensionality; \code{@} makes every
argument explicit).  The library{} carries \MirrorEq{} such lines (equations and, after the representation
changes below, squares) in \FilesPLVEq{} files, each proved (checked by
the Lean kernel). The mirror of $P_1$, the original \pysem version
(Section~\ref{sec:pysem}), is version V0. The derivation produces the later versions in the order they
reach main: V$n$ comes from V$(n{-}1)$ by a round of the loop of Section~\ref{sec:loop} or, at an update of \pysem,
by the re-derivation of Section~\ref{sec:evolve}. A round proceeds by \emph{steps}, each of which
changes one or more definitions, or only the proofs of their equations, and comes with those proofs.

\paragraph{The certificate.} The top definition of the mirror is the run function of Section~\ref{sec:pysem}, and
its equation is the certificate:
\begin{quote}
\textbf{Certificate} (\code{PLV.runProgramDetailed\_eq}).\\
\code{@PLV.runProgramDetailed = @PySem.runProgramDetailed}
\end{quote}
It is an equality of functions with no hypotheses: for every implementation-defined setting \code{choices}, every
fuel, every main program and every set of importable sources, V$n$ and \pysem return the same observable, at the
same fuel. Its statement is pinned: a statement hash fixes its text and the build re-checks it at every merge, so no
step can weaken it short of a hash collision. The \code{PySem.runProgramDetailed} it names is that
of the commit being checked: the pin fixes the statement, not \pysem's definitions, which move only by updates
(Section~\ref{sec:pysem}; how the chain follows them, Section~\ref{sec:evolve}). V0 is certified on the main branch, where the Lean kernel accepts the certificate after a
bootstrap of \VZeroBuilds{} builds (Appendix~\ref{app:derive-boot}); every later version must build with the
certificate unchanged.

\paragraph{Local steps.} Each equation is proved from the equations of the callees, by congruence: the proof
unfolds \code{PLV.f} once, replaces each callee \code{PLV.g} by \code{PySem.g} with \code{PLV.g\_eq}, and what
remains is \code{PySem.f}. A proof uses its callees' equations by name, never their bodies. A \emph{local
step} therefore rewrites some definitions and re-proves their own equations with the statements unchanged; the
callers' proofs still check, and so does the certificate at the top of the same chain
(Figure~\ref{fig:descent}a). Two local steps on disjoint definitions compose like two edits of different
functions (Appendix~\ref{app:derive-mirror}).

\paragraph{Representation changes.} Some speed-ups need a different data type, shared by many definitions: Python
lists stored as arrays rather than linked lists, for instance. After such a \emph{representation change}
\code{PLV.f} and \code{PySem.f} no longer have the same type, and their equation cannot even be stated. It becomes a
\emph{commuting square} through an abstraction function \code{abs} from the new representation to the old, one per
operation:
\[
  \code{abs} \circ f' = f \circ \code{abs},
\]
that is, running the new operation $f'$ and then abstracting gives what abstracting and then running the old $f$
gives. This is data refinement in the sense of \citet{hoare1972}, but only inside a proof: at the top, \code{abs}
maps the initial state to \pysem's and leaves the observable unchanged, so the squares compose back into the
certificate, which remains an equality (Figure~\ref{fig:descent}a; Appendix~\ref{app:derive-square}).

\paragraph{The reduction.} Call an implementation \emph{feasible} if the Lean kernel accepts its pinned statement
against the \pysem of its commit; at one \pysem version the feasible set is one function, \pysem's run function,
realised by many programs. Let $B_0$, the \emph{core
benchmark}, be a fixed set of Python programs (Section~\ref{sec:results}) whose outputs must equal CPython's, and
let the \emph{cost} $s(V)$ of an implementation $V$ be the geometric mean over $B_0$ of the run time of its compiled
interpreter divided by CPython's: a slowdown factor. Certification becomes
\[
  \min_{V \text{ feasible}} \; s(V),
\]
improved by iterates V0, V1, \dots, V$n$ that all lie in the feasible set (Figure~\ref{fig:descent}b). V0
is feasible by construction, and a step whose proof the Lean kernel rejects produces no version, so every iterate
is certified and correctness is never traded for speed: not penalised, not relaxed, not restored afterwards.
An update moves the feasible set, and the moved set is disjoint from the old one: the update changes the output of
its CPython probe, so no implementation equals both \pysem versions. The statement stays fixed, and
the latest version re-enters the moved set by a re-derivation (Figure~\ref{fig:descent}b;
Section~\ref{sec:evolve}). The
same reduction, applied to one program against its own earlier version, is the agentic verified optimisation
of \citet{ye2026agenticopt}; here the reference is not an earlier program but the language's meaning, written to be
read against the Language Reference, and what agents optimise is the interpreter of every program, its shared
representations changed through commuting squares. The
feasible set is narrower than ``computes the same function'': the equality holds at the same fuel, so a
version may not add or remove a call through the interpreter's recursion, which excludes, for instance, compiling
to bytecode or unfolding that recursion (Appendix~\ref{app:derive}). Compiled programs (Section~\ref{sec:results})
lie outside this set: each carries its own theorem, for its own program, against the same specification. The method is a heuristic search; it claims no
optimum, and a round need not be faster. The
cost is measured on compiled code while the certificate is about the definitions; that the compiled code computes
the definitions rests on Lean's compiler and runtime, trusted (Section~\ref{sec:outlook}). The steps are discrete rewrites, not moves along a gradient: a step without its
proof is rejected, not projected back.

\section{The loop}
\label{sec:loop}

Untrusted agents propose steps on disjoint definitions in parallel, where a profile says time goes; the profile runs
on a suite of programs that grows as a curriculum, while the cost stays measured on the fixed core $B_0$.
The Lean kernel, on a build service the agents cannot reach, decides, and a planted wrong variant of a definition
shows that it says no.

\paragraph{One round.} A \emph{round} is one iteration of the speed lane's loop: round V$n$ produces V$n$ from V$(n{-}1)$ in six
phases (Figure~\ref{fig:loop}). \emph{Profile}: V$(n{-}1)$ runs every program of the suite $B(n)$ under a
sampler, and each sample is charged to the definition that owns it; the \emph{profile} is the resulting share of run
time per definition. The suite $B(n)$ is $B_0$ together with the programs admitted once V$(n{-}1)$ or an earlier version closed{} (the curriculum, below). \emph{Decompose}: the hot definitions are grouped into regions,
pairwise disjoint in the definitions a step there would change. \emph{Dispatch}: one agent per region, each on a
branch of its own. An \emph{agent} is a process driven by a language model (\RecTokensModel) that proposes one step with its proof;
it is not trained, receives no reward and has no say in acceptance. \emph{Check}: a build service checks each
branch with the Lean kernel. \emph{Measure}: the steps that pass are timed. \emph{Merge}: the kept steps are merged,
and the checked merge is V$n$. The round closes by recording the version, its cost and the lessons that shape the
next plan (parameters, briefs and forbidden changes: Appendix~\ref{app:loop}).

\begin{figure*}[t]\centering\begin{tikzpicture}[
  font=\sffamily\scriptsize, x=1cm, y=1cm,
  box/.style={draw=plgray, rounded corners=2pt, fill=white, align=center, inner sep=3pt, line width=0.6pt},
  stp/.style={box, minimum width=2.48cm, text width=2.28cm, minimum height=3.15cm, anchor=north},
  stt/.style={anchor=north, align=center, text width=2.28cm, inner sep=0pt},
  trust/.style={box, draw=plblue, fill=plblue!7, line width=0.8pt},
  agent/.style={box, draw=plorange, fill=plorange!4, dashed, line width=0.8pt},
  spec/.style={box, draw=plpurple, fill=plpurple!6, line width=0.8pt, inner sep=2pt, text width=2.2cm, anchor=south},
  data/.style={box, fill=plgray!12},
  role/.style={font=\sffamily\tiny\bfseries, text=white, fill=#1, rounded corners=1pt, inner sep=1.2pt},
  arr/.style={-{Stealth[length=1.8mm]}, line width=0.6pt, draw=black!70},
  arro/.style={-{Stealth[length=1.8mm]}, line width=0.7pt, draw=plorange, dashed},
  tag/.style={font=\sffamily\tiny\bfseries, text=black!65, inner sep=1pt},
  tago/.style={font=\sffamily\tiny\bfseries, text=plorange, inner sep=1pt},
]
\begin{scope}[yshift=6mm]
\node[trust, minimum width=16.08cm, text width=15.7cm, minimum height=0.55cm] (inv) at (8.04, 3.6)
  {\textbf{Invariant:} every V$n$ is certified to print what the PySem of its commit prints; a step whose proof fails is not merged};

\node[data, minimum width=13.36cm, minimum height=0.8cm] (bn) at (6.68, 2.5) {};
\node[anchor=west, align=left, inner sep=1pt] (bntxt) at (0.15, 2.5)
  {\textbf{Suite $B(n)$} = $B_0$ $\cup$ the programs admitted up to V$(n{-}1)$;\\
   later stages are admitted as the versions improve};
\fill[plgray!45] (9.15, 2.32) rectangle (10.3, 2.68);
\fill[plgray!25] (10.3, 2.32) rectangle (12.2, 2.68);
\draw[plgray, line width=0.4pt] (9.15, 2.32) rectangle (12.2, 2.68) (10.3, 2.32) -- (10.3, 2.68);
\node[font=\sffamily\tiny, inner sep=0.5pt] (bseg0) at (9.725, 2.5) {$B_0$};
\node[font=\sffamily\tiny, inner sep=0.5pt] (bseg1) at (11.25, 2.5) {admitted};
\draw[arr] (12.25, 2.5) -- (13.2, 2.5) node[tag, midway, above=0.5pt] (tgrow) {GROWS};
\node[data, minimum width=2.48cm, text width=2.28cm, minimum height=0.8cm] (b0) at (14.84, 2.5)
  {\textbf{Core $B_0$}, fixed:\\ cost $s(\mathrm{V}n)$, once per version};
\end{scope}

\foreach \i in {0,...,5} \node[stp] (s\i) at ({1.24 + 2.72*\i}, 2.15) {};

\node[spec] (claim) at ([yshift=4pt]s1.south) {\textbf{spec lane}: claimed definitions skipped};
\node[spec] (gate) at ([yshift=4pt]s5.south) {\textbf{gate}: a pending re-derivation lands first};

\foreach \i/\ttl/\low/\desc in {
  0/Profile/s0.south/{run V$(n{-}1)$ on $B(n)$; share of time and{} of allocation per definition},
  1/Decompose/claim.north/{regions of disjoint definitions, ranked by the Amdahl bound},
  2/Dispatch/s2.south/{one agent per region, each on a branch of its own},
  3/Check/s3.south/{statements pinned; a planted wrong variant of a definition must fail},
  4/Measure/s4.south/{outputs equal CPython's; A/B on the programs where the changed definitions are hot},
  5/Merge/gate.north/{kept steps on an integration branch whose build passes: V$n$}} {
  \node[stt] (sh\i) at ([yshift=-4pt]s\i.north) {\textbf{\small\the\numexpr\i+1\relax.~\ttl}};
  \node[stt, anchor=center] (st\i) at ($(sh\i.south)!0.5!(sh\i.south |- \low)$) {\desc};
}
\foreach \i [evaluate=\i as \j using int(\i+1)] in {0,...,4} \draw[arr] (s\i.east) -- (s\j.west);
\draw[arr] (bn.south -| s0) -- (s0.north) node[tag, midway, right=1pt] (tprog) {PROGRAMS};
\draw[arr] (bn.south -| s4) -- (s4.north) node[tag, midway, left=1pt] (thot) {HOT PROGRAMS};
\draw[arr] (b0.south) -- (s5.north) node[tag, midway, right=1pt] (tcost) {COST};

\node[agent, minimum width=3.0cm, minimum height=1.0cm, anchor=north] (ag) at (4.65, -1.6)
  {\textbf{Agents}\\ untrusted: one step\\ with its proof};
\coordinate (xb) at (5.8, 0);
\draw[arro] (s2.south -| xb) -- (ag.north -| xb) node[tago, midway, left=1pt] (tbrief) {BRIEF};
\node[trust, minimum width=2.5cm, minimum height=1.0cm, anchor=north] (bs) at (8.95, -1.6)
  {\textbf{Build service}:\\ the Lean kernel\\ checks the pinned\\ theorem};
\draw[arro] (ag.east) -- (bs.west |- ag.east) node[tago, midway, above=1pt, align=center] (tbr) {BRANCH\\[-1pt]+ PROOF};
\coordinate (xv) at (8.5, 0);
\draw[arr] (bs.north -| xv) -- (s3.south -| xv) node[tag, midway, left=1pt] (tver) {VERDICT};
\node[box, minimum width=5.28cm, minimum height=1.75cm, anchor=north] (acc) at (13.08, -1.6) {};
\node[anchor=north west, inner sep=1pt] (acct) at (10.55, -1.65) {\textbf{Acceptance}};
\node[anchor=north west, align=left, inner sep=1pt] (accs) at (10.55, -1.98)
  {score: the A/B\\ speed-up above\\ a threshold};
\draw[plgray, line width=0.4pt] (12.65, -1.98) -- (12.65, -3.25);
\node[anchor=north west, align=left, inner sep=1pt] (accm) at (12.75, -1.98)
  {memory bar:\\ peak memory relative\\ to CPython below\\ a threshold};
\draw[arr] (s4.south) -- (s4.south |- acc.north);
\coordinate (xk) at (14.6, 0);
\draw[arr] (acc.north -| xk) -- (s5.south -| xk) node[tag, midway, right=1pt, align=left] (tkept) {KEPT\\[-1pt] STEPS};

\node[data, minimum width=13.36cm, text width=12.96cm, minimum height=0.7cm] (mem) at (6.68, -3.95)
  {\textbf{Record of the round}: the version, its cost and its steps; predicted against measured gain;
   lessons that shape the next plan};
\coordinate (xo) at (15.85, 0);
\draw[arr] (s5.south -| xo) |- (mem.east) node[tag, pos=0.75, above=1pt, align=center] (tout) {V$n$ + LESSONS};
\coordinate (xm) at (2.9, 0);
\draw[arr] (mem.north -| xm) -- (s1.south -| xm) node[tag, pos=0.5, left=1pt] (tplan) {NEXT PLAN};

\node[role=plgray!80!black, anchor=south west] (rlane) at (inv.north west) {SPEED LANE: ROUND V$n$};
\node[role=plgray!80!black, anchor=south west] (rcur) at (bn.north west) {CURRICULUM};
\node[role=plgray!80!black, anchor=south east] (robj) at (b0.north east) {OBJECTIVE};
\node[role=plgray!80!black, anchor=south west] (rprof) at (s0.north west) {PROFILE};
\node[role=plgray!80!black, anchor=south west] (rscore) at (acc.north west) {SCORE};
\node[role=plblue, anchor=south east] (rcon) at (bs.north east) {CONSTRAINT};
\end{tikzpicture}\input{figs/loop-cap}\end{figure*}

\paragraph{The agents are untrusted.} A component is \emph{trusted} if the guarantee depends on its being correct;
an \emph{untrusted} one can cause rejections, not wrong versions, short of two holes. We assume that agents err, not
that they attack: an attacking agent could exploit the two holes Section~\ref{sec:outlook} names, the unenforced
ban on foreign code and a statement pin that is not cryptographic. They propose, and the
\emph{build service} decides. It merges a branch into the main branch, checks with the Lean kernel every theorem in
the main branch's \emph{target list}, the pinned certificate among them, and returns a \emph{verdict}, pass or
fail. The target list is read from main and the toolchain is frozen, so a branch can neither drop the target
that would fail it nor change the checker. The \emph{harness}, the scripts that run programs under an implementation
and under CPython, compare their outputs and time them, is out of the agents' reach as well.

\paragraph{Steps compose.} By congruence (Section~\ref{sec:approach}), a proof uses its callees' equations, not
their bodies, so two steps on disjoint definitions each re-prove their own equations, with the statements unchanged,
and their merge needs no new proof. A representation change is the exception: it changes a type that many
definitions share, is disjoint from none of them, and is deferred to rounds of its own. Still, a round merges its
steps on an \emph{integration branch}, whose own build must pass before anything is based on it or it reaches
main. A version merged at most \RecStepsPerRoundMax{} steps, and the merged head of every
version passed the build service with the pinned theorem checked by the Lean kernel.

\paragraph{The constraint bites.} Each merged step but \RecStepsWithoutControl{} came with a
\emph{control}, a branch that plants a wrong variant of a definition the step changed (for a proof-tooling step, a proof that
loops) and must fail, in the spirit
of mutation analysis~\citep{demillo1978}; all \RecControls{} controls failed. The control of V0 plants \code{i + n + 1} in
\code{\VZeroCtlFirst}: every other target builds, and the build fails at \VZeroCtlLemmas{} equations of
\code{\VZeroCtlModules}, starting with that definition's own.

\paragraph{Measure and accept.} The harness requires a passing step's outputs to equal CPython's and times it by
\emph{A/B measurement}: its version against the version it started from, interleaved on the same machine, per
program, on the programs of $B(n)$ where its changed definitions are hot, taking the median of repeated runs. That
speed-up is the step's \emph{score}, and a step that changes run-time code and scores below a threshold is not merged, with
the exceptions Section~\ref{sec:results} lists, the square frame among them
(Appendix~\ref{app:loop}). The score is a local proxy: the cost $s(\mathrm{V}n)$ on $B_0$ is measured once per
version, after the merge, so a round can end slower than the one before (Section~\ref{sec:results}).

\paragraph{The profile chooses.} The profile decides where a step is worth trying. If a region holds a share $p$ of
the run time, no step inside it can speed the profiled run up by more than $1/(1-p)$~\citep{amdahl1967}, and regions
are ranked by that bound. The profile is a heuristic: it ranks candidates but neither accepts nor rejects them, and it
is not a gradient, since it gives no direction in which to rewrite. Section~\ref{sec:results} says what its shares can and cannot predict.

\paragraph{The curriculum.} A profile taken only on the sorting and graph programs of $B_0$ ranks only what they
exercise. The suite that drives it therefore grows, and growing it is the second role of the curriculum,
the process beside the derivation that Section~\ref{sec:pysem} introduced on fidelity: here its role is cost.
$B(n)$ admits programs of later stages (code styles and classic algorithms, inputs built for worst cases,
library-scale programs, then training-like ones; library-scale programs are \emph{adapted} from the source of
CPython's \code{difflib} and \code{json} and of \code{tomli}, rewritten where they leave the subset, and import none
of them) as the versions improve, under a time budget, once a version has closed. Admission in stages is what the
word means in \citet{bengio2009}, but no model is trained: the staged suite changes what is profiled, not a
learner. The suite grows beside the derivation (Figure~\ref{fig:curriculum}): programs of later stages are
admitted in queue order while the suite stays within the budget, worst-case inputs among them, and every admitted
program is re-measured at every version, so a step that slows
one returns to the derivation as a \emph{regression}. On cost the curriculum is thus a
\emph{regression watch}: the certificate holds for every program and leaves the curriculum cost to watch, never the
implementations' correctness against \pysem, so an admitted program can make a version slow, never
wrong. The objective does not move: cost stays $s(\mathrm{V}n)$ on the fixed $B_0$, which the
curriculum does not touch, so all versions remain comparable.  The profile{} also charges allocation to definitions, and acceptance has a \emph{memory bar}: a step
that raises a program's peak memory by more than \RecMemTradePct\,\% is merged only as a recorded trade of space
for time, and a step that cuts peak memory by \RecMemItemPct\,\% or more with no time loss is merged below the
time threshold. The bar sits beside the score, not in the objective, and the Lean kernel does not check it.

\begin{figure*}[t]\centering\begin{tikzpicture}[
  font=\sffamily\scriptsize, x=1cm, y=1cm,
  box/.style={draw=plgray, rounded corners=2pt, fill=white, align=center, inner sep=3pt, line width=0.6pt},
  trust/.style={box, draw=plblue, fill=plblue!7, line width=0.8pt},
  adv/.style={box, draw=plorange, fill=plorange!4, line width=0.8pt},
  data/.style={box, fill=plgray!12},
  role/.style={font=\sffamily\tiny\bfseries, text=white, fill=#1, rounded corners=1pt, inner sep=1.2pt},
  arr/.style={-{Stealth[length=1.8mm]}, line width=0.6pt, draw=black!70},
  arra/.style={-{Stealth[length=1.8mm]}, line width=0.7pt, draw=plorange},
  tag/.style={font=\sffamily\tiny\bfseries, text=black!65, inner sep=1pt},
  taga/.style={font=\sffamily\tiny\bfseries, text=plorange, inner sep=1pt},
]
\node[trust, minimum width=16.08cm, text width=15.7cm, minimum height=0.55cm] (cert) at (8.04, 4.5)
  {\textbf{Certificate:} every V$n$ prints what PySem prints, on every program; an admitted program can make
   V$n$ slow, never wrong};

\node[box, minimum width=4.0cm, text width=3.7cm, minimum height=2.2cm] (der) at (2.0, 2.3)
  {\textbf{\small Derivation}\\[3pt] round V$n$: certified steps where\\ the profile of V$(n{-}1)$ on $B(n)$\\
   says time goes\\[3pt] \textbf{minimises} the cost};
\node[data, minimum width=4.5cm, minimum height=1.6cm] (suite) at (7.45, 2.6) {};
\node[anchor=north, inner sep=1pt] (stitle) at (7.45, 3.32) {\textbf{\small Suite $B(n)$}, drives the profile};
\fill[plgray!45] (5.5, 2.38) rectangle (6.5, 2.72);
\fill[plorange!12] (6.5, 2.38) rectangle (7.55, 2.72);
\fill[plorange!24] (7.55, 2.38) rectangle (8.5, 2.72);
\fill[plorange!38] (8.5, 2.38) rectangle (9.4, 2.72);
\draw[plgray, line width=0.4pt] (5.5, 2.38) rectangle (9.4, 2.72) (6.5, 2.38) -- (6.5, 2.72)
  (7.55, 2.38) -- (7.55, 2.72) (8.5, 2.38) -- (8.5, 2.72);
\foreach \x/\t in {6.0/{$B_0$}, 7.025/{stage 2}, 8.025/{stage 3}, 8.95/{stage 4}}
  \node[font=\sffamily\tiny, inner sep=0.5pt] at (\x, 2.55) {\t};
\draw[-{Stealth[length=1.4mm]}, line width=0.5pt, draw=plorange] (6.6, 2.2) -- (9.35, 2.2)
  node[taga, midway, below=0.5pt] (tharder) {LATER STAGES};

\node[adv, minimum width=5.18cm, text width=4.9cm, minimum height=5.7cm, anchor=north] (cur) at (13.49, 3.4) {};
\node[anchor=north, align=center, text width=4.9cm, inner sep=1pt] (ctitle) at (13.49, 3.32)
  {\textbf{\small Curriculum}\\[1pt] after each version, prepares programs of later stages and
   \textbf{admits} them under a time budget:};
\node[anchor=north west, align=left, text width=4.85cm, inner sep=1pt] (moves) at (11.0, 1.86)
  {\begin{itemize}[leftmargin=0.75em, itemsep=1pt, topsep=0pt, parsep=0pt, label={\color{plorange}\textbullet}]
   \item \textbf{worst-case inputs}: a quicksort killer, colliding hashes, naive string search, degenerate trees,
         quadratic idioms
   \item \textbf{later stages}: library-scale (interpreters, parsers), then training-like (autograd)
   \item \textbf{uncovered features}: language features no admitted program exercises yet
   \item \textbf{regression watch}: every admitted program at every version
   \end{itemize}};

\coordinate (yv) at (0, 3.82);
\draw[arr] (der.north |- der.north) -- (der.north |- yv) -| (cur.north)
  node[tag, pos=0.25, above=0.5pt] (tvn) {V$n$, ONCE ITS ROUND CLOSES};
\draw[arra] (cur.west |- suite.east) -- (suite.east) node[taga, midway, above=1pt] (tadm) {ADMITS};
\draw[arr] (suite.west) -- (suite.west -| der.east) node[tag, midway, above=1pt] (tprof) {PROFILE};

\node[data, minimum width=4.5cm, text width=4.2cm, minimum height=1.1cm] (find) at (7.45, -0.45)
  {\textbf{Findings}: regressions, outliers,\\ candidates the subset refuses};
\draw[arra] (cur.west |- find.east) -- (find.east) node[taga, midway, above=1pt] (trep) {REPORTS};
\coordinate (xi) at (3.4, 0.78);
\draw[arr] (find.north) |- (xi) node[tag, pos=0.75, above=1pt] (tint) {INTAKE} -- (xi |- der.south);
\node[data, minimum width=4.0cm, text width=3.7cm, minimum height=1.1cm] (b0) at (2.0, -0.45)
  {\textbf{Core $B_0$}, fixed: the cost $s(\mathrm{V}n)$ and the curve; the curriculum cannot change it};
\coordinate (xc) at (1.4, 0);
\draw[arr] (b0.north -| xc) -- (der.south -| xc) node[tag, midway, left=1pt] (tcost) {COST};

\node[box, minimum width=5.18cm, text width=4.9cm, minimum height=1.0cm, anchor=north] (rules) at (13.49, -2.45)
  {\textbf{Admission rules}: output equal to CPython's, exit 0; the suite within the time budget; stages in order;
   an admitted program is never edited};

\foreach \x/\w/\c/\t in {0/2.55/plgray!30/{round V$n$}, 2.55/1.2/plorange!25/{admit},
                         3.75/2.55/plgray!30/{round V$(n{+}1)$}, 6.3/1.2/plorange!25/{admit},
                         7.5/2.4/plgray!30/{round V$(n{+}2)$}}
  { \fill[\c] (\x, -1.75) rectangle ++(\w, 0.42); \node[font=\sffamily\tiny, inner sep=0.5pt] at (\x+\w/2, -1.54) {\t}; }
\draw[plgray, line width=0.4pt] (0, -1.75) rectangle (9.9, -1.33);
\draw[arr] (9.9, -1.54) -- (10.45, -1.54);
\node[anchor=north west, inner sep=1pt, text width=10.2cm] (turns) at (0, -1.82)
  {\textbf{Turns}: the derivation's steps land during a round, the curriculum's admissions between rounds};

\node[role=plgray!80!black, anchor=south west] (rmin) at (der.north west) {MINIMISER};
\node[role=plorange, anchor=south east] (radv) at (cur.north east) {WATCH};
\node[role=plgray!80!black, anchor=south west] (robj) at (b0.north west) {OBJECTIVE};
\node[role=plblue, anchor=south east] (rcon) at (cert.north east) {CONSTRAINT};
\end{tikzpicture}\input{figs/curriculum-cap}\end{figure*}

\paragraph{The method: Lean-Blockchain Agentic Coding.} The loop instantiates a general method, named after the
blockchain~\citep{nakamoto2008} for five correspondences and no more. The \emph{genesis rule} is the pinned
statement: its hash is fixed in  the constitution of the code base, out of the agents' reach. A
\emph{block} is a merged version $\mathrm{V}(n{+}1)$, a merge commit on main that descends from $\mathrm{V}n$,
accepted only with its proof. \emph{Validation} is the Lean kernel re-checking the pinned theorem at every
version's merge: a proof of equality with \pysem, not of work. \emph{Untrusted proposers}: agents propose steps in
parallel; invalid ones are rejected, and a block merges the valid ones that pass the gain test, which is measured,
not proved, and is re-checked before main. The \emph{chain} is main's hash-linked history: every version's
proof can be re-checked from its commit with the frozen toolchain, while the measurements are recorded (with
a SHA-256 manifest), not replayable. Mechanically, this is git with a required check; what the name adds is
that a block's proof can be re-checked from its commit by anyone with the  code{} and the Lean toolchain, without trusting the proposer
or the validator; its gain, the ban on foreign code and the owner agent's review of changes to trusted paths
(Section~\ref{sec:outlook}) cannot. The nearest precedent is proof-carrying code~\citep{necula1997}, code
shipped with a proof that a small checker accepts; here the code changes block by block and the checker is
the Lean kernel. Blockchains have been combined with proof checkers before~\citep{brown2025proofgold,lim2021blockchain}.
How the method absorbs an update of \pysem, a specification change, is told in Section~\ref{sec:evolve};
Section~\ref{sec:outlook} says where the analogy breaks.

\section{When the meaning moves}
\label{sec:evolve}

\pysem must move: by updates toward CPython (Section~\ref{sec:pysem}) and, as a design, by refactors that keep its
observable behaviour on every run that ends within fuel; the derivation follows every move without voiding its
chain. A specification under attack that could not move would carry its errors into every certificate,
and one whose every move voided the chain would make certifying a growing system as costly and brittle as it has
been elsewhere. The way out fixes the statement and lets its reference move: the pinned statement of
Section~\ref{sec:approach} never changes, the \pysem it names is the \pysem version of the commit at which it is
checked, and that \pysem version moves only by updates, each evidenced against CPython and reviewed before it
lands. Each version's certificate is therefore stated directly against the \pysem of its own commit and
proved incrementally, so earlier versions stay certified against theirs while the latest is re-derived on the new
\pysem (Figure~\ref{fig:pysemevol}).

\begin{figure*}[t]\centering\begin{tikzpicture}[
  font=\sffamily\scriptsize, x=1cm, y=1cm,
  box/.style={draw=plgray, rounded corners=2pt, fill=white, align=center, inner sep=3pt, line width=0.6pt},
  trust/.style={box, draw=plblue, fill=plblue!7, line width=0.8pt},
  agent/.style={box, draw=plorange, fill=plorange!4, dashed, line width=0.8pt},
  design/.style={box, draw=plblue, fill=white, dash pattern=on 4pt off 2pt, line width=0.8pt},
  spec/.style={box, draw=plpurple, fill=plpurple!6, line width=0.8pt},
  data/.style={box, fill=plgray!12},
  stage/.style={minimum height=4.15cm, anchor=south west},
  txt/.style={align=left, inner sep=1pt, anchor=north west},
  ttl/.style={font=\sffamily\scriptsize\bfseries, align=left, inner sep=1pt, anchor=north west},
  role/.style={font=\sffamily\tiny\bfseries, text=white, fill=#1, rounded corners=1pt, inner sep=1.2pt},
  arr/.style={-{Stealth[length=1.8mm]}, line width=0.6pt, draw=black!70},
  arro/.style={-{Stealth[length=1.8mm]}, line width=0.7pt, draw=plorange, dashed},
  arrd/.style={-{Stealth[length=1.8mm]}, line width=0.7pt, draw=plblue, dash pattern=on 4pt off 2pt},
  tag/.style={font=\sffamily\tiny\bfseries, text=black!65, inner sep=1pt},
  tagd/.style={font=\sffamily\tiny\bfseries, text=plblue, inner sep=1pt},
  ptag/.style={font=\sffamily\tiny, text=black, inner sep=0.5pt},
]
\node[agent, stage, minimum width=3.55cm] (cur) at (0, 1.1) {};
\node[ttl] (curt) at (0.08, 5.18) {1. Adversarial curriculum};
\node[data, text width=3.05cm, anchor=north] (suite) at (1.775, 4.78)
  {\textbf{Test suite}, growing (adapted CPython tests among them), run under $P_k$ and under CPython};
\node[data, text width=3.05cm, anchor=north] (find) at ([yshift=-0.2cm]suite.south)
  {each disagreement a \textbf{finding}: unfaithful, gap, or allowed difference (not amended)};

\node[design, stage, minimum width=3.7cm] (ref) at (4.1, 1.1) {};
\node[ttl] (reft) at (4.18, 5.18) {2. Refactor $P_k^i \to P_k^{i+1}$};
\node[txt, text width=3.45cm] (refx) at (4.2, 4.66)
  {structure for maintainability; the score must not drop;\\[3pt]
   observable behaviour kept on every run that ends within fuel, certified against the frozen previous
   version;\\[3pt]
   candidate $P_4^1$: byte-identical on the test suite};

\node[trust, stage, minimum width=3.3cm] (upd) at (8.5, 1.1) {};
\node[ttl] (updt) at (8.58, 5.18) {3. Update $P_k^m \to P_{k+1}$};
\node[txt, text width=3.05cm] (updx) at (8.6, 4.72)
  {toward CPython: fixes a batch of findings;\\[3pt]
   each change with its CPython probe (fails before, passes after) and a recorded decision;\\[3pt]
   reviewed in full by the owner agent before it lands};

\node[spec, stage, minimum width=4.25cm] (sl) at (12.65, 1.1) {};
\node[ttl] (slt) at (12.73, 5.18) {4. Spec lane: re-derivation};
\node[agent, text width=3.9cm, anchor=north] (slag) at (14.775, 4.78)
  {\textbf{Agents} re-derive V$n$ on $P_{k+1}$: the mirror regenerated, the definitions that depend on an amended
   one re-proved};
\node[trust, text width=3.9cm, anchor=north] (lk) at ([yshift=-0.3cm]slag.south)
  {\textbf{The Lean kernel} checks the pinned theorem against $P_{k+1}$};
\draw[arro] (slag.south) -- (lk.north);
\node[data, inner sep=2pt, anchor=south west] (vn) at (12.77, 1.22) {V$n$ on $P_k$};
\node[data, inner sep=2pt, anchor=south east] (vn1) at (16.75, 1.22) {V$(n{+}1)$ on $P_{k+1}$};
\draw[arr] (vn.east) -- (vn1.west);
\draw[arr] (lk.south -| vn1) -- (vn1.north);

\node[agent, fill=plgray!12, text width=6.6cm, minimum height=0.6cm, anchor=south west] (spd) at (10.0, 0)
  {\textbf{Speed lane}: the rounds of Fig.~\ref{fig:loop} keep lowering cost};
\draw[arr] (12.95, 1.1) -- (12.95, 0.6) node[tag, midway, right=1pt] (thold) {LANDS FIRST; HOLDS ITS MERGE};

\draw[arr] (3.55, 4.3) -- (4.1, 4.3) node[ptag, midway, above=1pt] (pk) {$P_k$};
\draw[arr] (7.8, 4.3) -- (8.5, 4.3) node[ptag, midway, above=1pt] (pkm) {$P_k^m$};
\draw[arr] (11.8, 4.3) -- (12.65, 4.3) node[ptag, midway, above=1pt] (pk1) {$P_{k+1}$};

\draw[arrd] (7.4, 5.25) -- (7.4, 5.65) -- (13.1, 5.65)
  node[tagd, midway, above=1pt] (thand) {HAND-OVER (DESIGN): RE-CERTIFIED AT EQUAL FUEL} -- (13.1, 5.25);

\draw[arr] (2.6, 1.1) -- (2.6, 0.65) -- (9.0, 0.65)
  node[tag, midway, above=1pt] (tfind) {FINDINGS, IN BATCHES} -- (9.0, 1.1);
\draw[arr] (9.5, 1.1) -- (9.5, 0.2) -- (0.9, 0.2)
  node[tag, midway, above=1pt] (tagain) {$P_{k+1}$: THE TEST SUITE ATTACKS AGAIN} -- (0.9, 1.1);

\node[role=plorange, anchor=south west] (rcur) at (cur.north west) {ATTACKS A-PY};
\node[role=plgray!80!black, anchor=south west] (rref) at (ref.north west) {DESIGN, NOT BUILT};
\node[role=plblue, anchor=south west] (rupd) at (upd.north west) {TRUSTED MEANING};
\node[role=plpurple, anchor=south east] (rsl) at (sl.north east) {RE-DERIVATION};
\end{tikzpicture}\input{figs/pysemevol-cap}\end{figure*}

\paragraph{Two kinds of steps on \pysem.} \pysem moves in two kinds of steps, never mixed. An \emph{update}
(Section~\ref{sec:pysem}) moves its behaviour toward CPython to fix the curriculum's findings. A
\emph{refactor} changes its structure for maintainability and keeps its observable behaviour on every run that ends
within fuel. We write $P_k^i$ for the $i$-th refactor of $P_k$, with $P_k^0 = P_k$: refactors run between
updates, and the update leaves from the last of them, $P_k^m \to P_{k+1}$. What a refactor aims at is set by
principles proposed for every \pysem version, among them a small \emph{core language} with sugar by translation:
\pysem's rules are defined on a small set of constructs, and every other construct is \emph{desugared}, rewritten
into simpler ones with the same meaning, by one generic traversal. A \emph{maintainability score} over the
principles that can be measured must not drop at a refactor. Measured afterwards on the \pysem versions, the
maintainability score fell at each of the last two updates and rose with the refactor candidate below, which is what motivates
refactors. Principles and maintainability score are on the curriculum's branch,
not on main.

\paragraph{The refactor, a design.} The certificate of a refactor states the equivalence of $P_k^{i+1}$ with the
frozen previous \pysem, $P_k^i$, on every run that ends within fuel. It is not an equality: running out of
fuel is an observable ending, and desugared code uses more fuel, so a run that ends within fuel under $P_k^i$ may
run out of it under $P_k^{i+1}$. The pinned statement is an equality at equal fuel, so a refactor too must
be followed by a re-certification of the chain, handed to the spec lane like an update (the dashed arrow of
Figure~\ref{fig:pysemevol}). The first candidate, $P_4^1$, desugars \code{with}, \code{match}, generator
expressions, \code{assert} and comparison chains on one generic traversal and is byte-identical to $P_4$ on the test
suite; its certificate is stated, not proved, and refactors remain a design.

\paragraph{Re-derivation.} An update $P_k^m \to P_{k+1}$, once the owner agent has reviewed it
(Section~\ref{sec:pysem}), goes to the spec lane, which makes a \emph{re-derivation}: the derivation carried over to
the new \pysem version as one version V$(n{+}1)$ built from V$n$. The generated mirror is
regenerated from $P_{k+1}$; of the definitions the derivation has optimised, only those whose proofs depend on an
amended definition are re-proved; and the Lean kernel checks the pinned theorems against $P_{k+1}$, the certificate
\code{PLV.runProgramDetailed\_eq} among them. Every other proof carries over unchanged,
because a proof uses its callees' equations, not their bodies (Section~\ref{sec:approach}): this is the incremental
proof. In the picture of Figure~\ref{fig:descent}b, the feasible set moves with \pysem, and the
re-derivation is the chain's re-entry into the moved set.

\paragraph{A specification change, absorbed.} In the terms of the method of Section~\ref{sec:loop}, an update is a
specification change, and the method absorbs it: a block re-certifies the head against the new \pysem, every earlier
block stays valid against the \pysem of its own commit, and the genesis rule, the pinned statement, does not
change. The owner agent's review, not the pin, decides when \pysem changes; why a wrong review
cannot break a certificate is told in Section~\ref{sec:outlook}. An update is measured like any version,
though its version is not a round: its factor on $B_0$ is the cost of the update, reported with the rounds in
Section~\ref{sec:results}.

\section{Results}
\label{sec:results}

We call each passage from one version to the next an \emph{iteration}: a round of the loop (Section~\ref{sec:loop})
or, at an update of \pysem, a re-derivation (Section~\ref{sec:evolve}). Over \RecRounds{} iterations the certified
implementation became \RecTotalSpeedup{} times faster on the core benchmark $B_0$ (\RecCoreN{} sorting and graph
programs), from \RecVzeroSlow{} to \RecVlatestSlow{} times slower than CPython, the cost of the \RecSpecN{} updates of
\pysem included. That is an average gain of \RecMeanGainPct\,\% per iteration, and of \RecRoundMeanGainPct\,\%
per round of the loop, the re-derivations left out. No version paid for its speed with its guarantee: the
merged head of every version passed the build service with the pinned theorem (\RecVerdictsPass{} of
\RecVersionsN), so each is certified against the \pysem of its own commit; the timed native code relies on Lean's
compiler and runtime, which are trusted (Section~\ref{sec:outlook}). The gain is not confined to $B_0$: the
\RecSuiteCommonN{} suite programs measured throughout became \RecSuiteSpeedup{} times faster over the iterations on
which the suite was re-measured, \RecSuiteMeanGainPct\,\% per iteration; run as certified compiled programs,
$B_0$ is \RecCompiledTotalSpeedup{} times faster than under the mirror of \pysem. The average is not the
typical iteration: the median factor is \RecMedianFactor, and the \RecTopReprN{} largest are representation
changes (Figure~\ref{fig:curve}).

\paragraph{Protocol.} Every number is generated from one snapshot of the record (taken \RecTaken); outputs are
identical to CPython~\RecCPython's. Each version ran once per program of $B_0$ on one host (\RecHost), shared at
times (load average \RecLoadMin{} to \RecLoadMax); the profile is taken on another (Appendix~\ref{app:loop}).
The \emph{factor} of an iteration is $s(\mathrm{V}(n{-}1))/s(\mathrm{V}n)$, the ratio of the slowdowns against
CPython before and after it; for a re-derivation it is the measured cost of the update it carries. The average gain
per iteration is the geometric mean of the factors less one, so that the total speed-up is the mean factor raised to
the number of iterations. A factor inside the \emph{noise band}, a version's spread over repeated runs at recorded
load, is not called faster. The only spread the record gives stands in: \RecRepeatPairs{} groups of repeated runs
(same binary, same suite program) differed by at most \RecRepeatSpread\,\%. This is a per-program spread
under light load, not the spread of a geometric mean at the loads recorded, so it bounds the noise from below.
A-Py was last run against CPython~\RecAPyCPython, a patch release apart from the timing runs.

\begin{figure*}[t]\centering\begingroup\let\xspace\empty\xdef\plCumLast{\RecCumLastV}\endgroup
\begin{tikzpicture}[font=\sffamily\scriptsize]
\begin{axis}[
  width=0.96\linewidth, height=6cm, clip=false,
  ymode=log, ymin=0.025, ymax=1.25,
  ytick={0.03,0.05,0.1,0.2,0.5,1}, yticklabels={0.03,0.05,0.1,0.2,0.5,1},
  xmin=-0.6, xmax=\plCumLast+0.6, xtick distance=5, minor xtick={1,...,\plCumLast},
  xlabel={iteration $n$}, ylabel={$s(\mathrm{V}n)/s(\mathrm{V}0)$},
  ymajorgrids, grid style={black!10},
  tick label style={font=\sffamily\footnotesize}, label style={font=\sffamily\footnotesize},
  legend style={font=\sffamily\scriptsize, draw=black!25, fill=white, inner sep=2pt, at={(0.98,0.96)},
    anchor=north east},
  legend cell align=left,
  legend entries={{$B_0$, certified implementation}, {re-derivation (\pysem update)}},
]
\input{facts_record_cum}
\node[anchor=south east, text=plblue, inner sep=2pt, yshift=5pt] at (axis cs:\plCumLast,\plCumLastY)
  {\RecCumSpeedup{}$\times$ faster than V0};
\end{axis}
\end{tikzpicture}\input{figs/cumcurve-cap}\end{figure*}

\paragraph{Where the gain comes from.} Of the \RecRounds{} factors, \RecFasterRounds{} exceed one, the largest
\RecMaxFactor; \RecFasterBeyondSpread{} exceed one by more than the repeat spread, and only these are called
faster. Computed from the versions' own times alone, without CPython's, \RecFasterRoundsPlv{} factors exceed
one as well; CPython's geometric mean on $B_0$ moved by at most \RecCpyDriftPct\,\% between consecutive
measurements. The iterations differ by the \emph{kind} of their steps: local steps
(Section~\ref{sec:approach}), representation changes (\RecReprRounds{} iterations), steps on compiled programs, the
re-derivations, and the iteration that built the \emph{square frame}: the abstraction function and commuting
squares for a new representation of the interpreter's state. The frame adds definitions and proofs beside those that
run (Appendix~\ref{app:derive-square}); its step's interleaved A/B, \RecFrameAB, is inside the repeat spread, and
its iteration's single full run, at load \RecFrameLoad, gave \RecFrameFactor: certified, not faster. The
representation changes after it rest on it, and they carry the largest factors. The gain is front-loaded
(Figure~\ref{fig:curve}):
after the last admission to the suite, only \RecLateBeyondSpread{} of the last \RecLateRounds{} factors exceed the
repeat spread, and together, with the costs of the updates among them, they made $B_0$ \RecLateCumFactor{} times
faster. A step's A/B is measured on the
programs where its region is hot, while the profile share is a share of the whole profiled suite, so the share
bounds the gain on the suite, not on those programs; representation changes were chosen from the plan of the round,
not from a single region, and have no share.

\paragraph{Steps.} Of the \RecStepsTried{} steps dispatched, \RecStepsMerged{} were merged (\RecStepsMergedAfter{}
more after the snapshot), \RecStepsRejected{} were rejected or dropped, \RecStepsProvedOnly{} proved but not merged
and \RecStepsOpen{} not finished. The acceptance rule merges a step that changes run-time code if its
interleaved A/B gain reaches \RecAcceptPct\,\% or it cuts peak memory without a time loss
(Section~\ref{sec:loop}); \RecStepsGainPassed{} merged steps passed that test. Of the other merged steps,
\RecStepsTooling{} are proof tooling, which changes no definition and no compiled code; one built the square frame,
merged by the operator as an exception, ahead of the representation changes that build on it; and \RecStepsBelowN{}
was merged at an A/B of \RecStepsBelowAB. The remaining \RecStepsNoAB{} have no per-step A/B in the record;
among them are \RecStepsNoABFirst{} steps of the first iteration, the step that compiled every program of $B_0$,
measured by $B_0$ run as compiled programs, and the steps of the last re-derivation, measured, as every
re-derivation is, by the factor of its iteration.

\paragraph{Compiled programs.} Steps also add \emph{compiled programs} by certifying
compilation~\citep{shao2010certified,leroy2009backend}: an untrusted generator specialises the interpreter to one
Python program, the first Futamura projection~\citep{futamura1999}, which Truffle~\citep{wurthinger2017truffle} and
PyPy~\citep{bolz2009pypy} use without a certificate, and the residual is a Lean definition that Lean's compiler turns
into native code. The Lean kernel checks each residual against the specialised interpreter, which is proved equal to
\pysem's run, so each compiled program, with its proof that it runs as \pysem, is certified. At the last
version with a compiled record every program of $B_0$ compiles, and run as compiled programs, with the same outputs,
$B_0$ is \RecCompiledSlow{} times slower than CPython: one run each, \RecCompiledOverPlv{} times faster than that
version's interpreter and \RecCompiledTotalSpeedup{} times faster than the mirror.

\paragraph{The \pysem updates.} The chain absorbed \RecSpecN{} updates of \pysem, each brought in by one
re-derivation and certified against the new \pysem version (Section~\ref{sec:evolve}). An update is measured
like any iteration: the factor of its re-derivation is the update's measured cost on $B_0$, never a gain, and ranged
from \RecSpecFactorMin{} to \RecSpecFactorMax. The costliest was traced in part to the loader, which
its parser made read the standard library's doctest imports. The rounds recover what an update costs: the
headline speed-up includes every update's cost. \pysem itself stays under attack: at the snapshot its test
suite, which grew with every update from \RecSpecSuiteFirstN{} programs at the first, holds \RecSpecSuiteN; \pysem
and CPython agree on \RecSpecAgreeN, and the open findings are \RecSpecUnfaithfulN{} unfaithful, \RecSpecGapN{} gaps
and \RecSpecOrderN{} allowed differences, per \pysem version in Table~\ref{tab:pysem}.

\paragraph{The suite.} The suite $B(n)$ that drives the profile adds to $B_0$ the programs admitted under a time
budget, in \RecAdmissionsN{} admissions (with $B_0$, \RecSuiteN{} programs); of stages \RecStagedStages,
\RecStagedN{} programs are built, not admitted. A program was resized to a time floor before its admission and
is frozen after it; a run counts only with the admitted file. The \RecSuiteCommonN{} programs measured at every
iteration of the series were measured partly before their admission and otherwise afterwards, so much of that
series is retrospective. It is also selected: these programs were chosen at their admission and
profiled from the next round on, so the suite's gains after that are on programs the profile has seen. The
suite's speed-up is a ratio of the implementations' own times, so it does not depend on CPython; its level against
CPython does, and uses one CPython baseline per program (the median over batches), since CPython's times for one
unchanged program, dominated by start-up, differed by up to \RecCPythonSpread\,\% between batches. Over the
\RecSuiteRoundsN{} iterations on which the suite was re-measured, its slowdown went from \RecSuiteFirstSlow{} to
\RecSuiteLatestSlow, falling at \RecSuiteFellN{} of them and changing within the repeat spread at the others: less
than on $B_0$, since the objective is not the whole workload, which is why the suite drives the profile. Peak memory
relative to CPython's (geometric mean on $B_0$) went from \RecMemFirst{} to \RecMemLatest, peaking at
\RecMemMax; the memory bar acts per step and per program (Section~\ref{sec:loop}).

\paragraph{What the averages hide, and two comparisons.} A geometric mean can improve while one program gets much
slower. In the suite record, \RecRegressBigN{} regressions of a single program from one version to the next reach a
factor of two or more: \RecRegAProg{}, \RecRegAFactor{} times slower, and \RecRegBProg{}, \RecRegBFactor{} times
slower, both in iterations of representation changes and both recovered later. The re-measurement of every
admitted program is what shows them. \emph{Held-out programs.} The \RecHeldN{} programs of the series admitted last
were measured from the start but profiled only after their admission: until then they were held out from the profile,
not from the agents, who can read them. Over the iterations before their admission they gained \RecHeldSpeedup{} times, against
\RecCoreSpeedupToHeld{} on $B_0$ over the same iterations: about \RecHeldTransferPct\,\% of the gain, on a
logarithmic scale, carried over to programs the profile never saw. They started nearer CPython (\RecHeldVzeroSlow{}
times slower under the mirror, against \RecVzeroSlow{} on $B_0$) and were \RecHeldSlow{} times slower at their
admission. \emph{Against the uncertified interpreter.} \sys also has an \emph{uncertified interpreter}: written
by hand in Lean, compiled by the same compiler and runtime, with the same parser, tested against CPython but with no
certificate; the derivation's instructions name it as a source of ideas, so it is the baseline the loop has been
steering towards, not an optimised interpreter. It was compared once, after \RecUncAbV{} of the \RecRounds{}
iterations, when it was \RecUncCoreSlow{} times slower than CPython on $B_0$ by one bench run. Timed by the
same interleaved A/B as a step (pinned core, interleaved rounds, medians), the certified version of that time took
\RecUncCorePrice{} times its time on $B_0$ (per program \RecUncCorePriceMin, \RecUncCorePriceMinProg, to
\RecUncCorePriceMax, \RecUncCorePriceMaxProg) and \RecUncSuitePrice{} times on \RecUncSuitePriceN{} admitted suite
programs (\RecUncSuitePriceMin, \RecUncSuitePriceMinProg, to \RecUncSuitePriceMax, \RecUncSuitePriceMaxProg); outputs
differed on \RecUncOutputsDiffer{} programs. The ratio measures how close the certified chain had come to the
baseline it was steered towards, not what certification costs against an optimised interpreter. Not done: an
ablation of the profile's ranking (steps chosen at random or in another order), and a comparison with other Python
implementations.

\paragraph{The research body.} A research loop of untrusted agents prepares higher-level moves as cards
(Figure~\ref{fig:research}; Appendix~\ref{app:research}), whose \emph{status} climbs: idea, surveyed (or refuted),
theory, demonstrated, benchmarked; adoption by a derivation step is recorded beside the status. Their theory goes into
the \emph{theory library}: Lean results proved (checked by the Lean kernel) ahead of need, which rounds may consult.
Over the \RecCyclesN{} research merges its theorems grew from \RecCertFirst{} to \RecCertLatest{} in
\RecModulesLatest{} modules, with \RecCardsLatest{} cards at the last. Derivation steps cite
\RecCitedCardsN{} cards: a proof-tooling step adopted the card on proof automation for the mirror's equations, with
no change at run time, and a representation change of the interpreter's state monad followed another card's design;
an agent's measurement refuted a card's claim that a cheaper rewrite should come first. Theory proved, not
adopted: Section~\ref{sec:outlook}.

\begin{figure*}[t]\centering\begin{tikzpicture}[
  font=\sffamily\scriptsize, x=1cm, y=1cm,
  box/.style={draw=plgray, rounded corners=2pt, fill=white, align=center, inner sep=3pt, line width=0.6pt},
  agent/.style={box, draw=plorange, fill=plorange!4, dashed, line width=0.8pt},
  trust/.style={box, draw=plblue, fill=plblue!7, line width=0.8pt},
  data/.style={box, fill=plgray!12},
  lane/.style={agent, minimum width=2.4cm, text width=2.2cm, minimum height=2.1cm},
  chip/.style={draw=plgray, rounded corners=1.5pt, fill=plgray!12, inner sep=1.6pt, font=\sffamily\scriptsize},
  arr/.style={-{Stealth[length=1.8mm]}, line width=0.6pt, draw=black!70},
  arro/.style={-{Stealth[length=1.8mm]}, line width=0.7pt, draw=plorange, dashed},
  arrd/.style={-{Stealth[length=1.8mm]}, line width=0.7pt, draw=plgray, dashed},
  tag/.style={font=\sffamily\tiny\bfseries, text=black!65, inner sep=1pt},
  tago/.style={font=\sffamily\tiny\bfseries, text=plorange, inner sep=1pt},
  tagd/.style={font=\sffamily\tiny\bfseries, text=plgray!80!black, inner sep=1pt},
]
\node[box, minimum width=2.0cm, text width=1.8cm, minimum height=3.5cm] (tg) at (1.0, 2.95)
  {\textbf{\small Research targets}\\[3pt] efficiency\\[2pt] parallelism on a shared heap\\[2pt]
   a priori resource control\\[3pt] \textit{each with its open questions}};

\node[lane] (kn) at (4.75, 3.8)
  {\textbf{\normalsize Knowledge}\\[2pt] literature and current research $\to$ principle cards; no Lean};
\node[lane] (th) at (7.75, 3.8)
  {\textbf{\normalsize Theory}\\[2pt] general-purpose Lean library, proved (checked by the Lean kernel)};
\node[lane] (pk) at (10.75, 3.8)
  {\textbf{\normalsize Package}\\[2pt] demonstrator, proof strategy and tactics, benchmark};
\draw[arr] (tg.east |- kn.west) -- (kn.west) node[tag, midway, above, align=center] (tq) {OPEN\\[-1pt]QUESTIONS};
\draw[arr] (kn.east) -- (th.west);
\draw[arr] (th.east) -- (pk.west);

\node[chip] (c0) at (3.55, 5.25) {idea};
\node[chip] (c1) at (5.75, 5.25) {surveyed};
\node[chip] (c2) at (7.75, 5.25) {theory};
\node[chip] (c3) at (9.95, 5.25) {demonstrated};
\node[chip] (c4) at (12.25, 5.25) {benchmarked};
\node[chip, dashed, fill=white, text=black!70] (c5) at (14.45, 5.25) {adopted};
\foreach \a/\b in {c0/c1, c1/c2, c2/c3, c3/c4} \draw[arr] (\a) -- (\b);
\draw[arrd] (c4) -- (c5);
\node[tagd, anchor=south] (none) at (c5.north) {NOT ADOPTED YET};
\node[tag, anchor=south west] (cs) at (c0.north west) {CARD STATUS};

\node[trust, minimum width=3.8cm, text width=3.6cm, minimum height=0.75cm] (ls) at (9.25, 1.7)
  {\textbf{Build service}\\ the Lean kernel decides};
\draw[arr] (ls.north -| th.south) -- (th.south) node[tag, midway, right=1pt] (tv1) {VERDICT};
\draw[arr] (ls.north -| pk.south) -- (pk.south) node[tag, midway, right=1pt] (tv2) {VERDICT};

\node[data, minimum width=3.0cm, text width=2.8cm, minimum height=1.8cm] (lib) at (14.0, 3.8)
  {\textbf{\normalsize Library reference}\\[2pt] generated from the cards; packages ready for derivation};
\draw[arr] (pk.east) -- (lib.west);
\node[box, minimum width=3.0cm, text width=2.8cm, minimum height=0.9cm] (dl) at (14.0, 1.45)
  {\textbf{Derivation loop} (Fig.~\ref{fig:loop})\\ profile-guided certified steps};
\draw[arro] (lib.south) -- (dl.north) node[tago, midway, right=1pt, align=left] (tad) {STEPS ADAPT,\\NOT AS-IS};
\node[data, minimum width=3.0cm, text width=2.8cm, minimum height=0.75cm] (rec) at (14.0, -0.2)
  {\textbf{Derivation record}: lessons, blocked steps, gains that saturate};
\draw[arr] (dl.south) -- (rec.north);
\draw[arr] (rec.west) -- node[tag, pos=0.3, above] (tnq) {NEW QUESTIONS} (tg.south |- rec.west) -- (tg.south);

\node[anchor=north west, text width=4.1cm, align=left, inner sep=1pt, text=black!75] (why) at (2.85, 2.5)
  {\textbf{Why a second loop.} Profile-guided steps saturate as the profile flattens; a representation
   change or parallel execution is a larger move than any single step.};
\end{tikzpicture}\input{figs/research-cap}\end{figure*}

\paragraph{Effort.} The \emph{effort} of certification is build attempts per merged step and tokens, in dollars, per
round. The \RecAttemptsSteps{} merged steps whose attempts are numbered took \RecAttemptsMin{} to \RecAttemptsMax{}
build attempts (median \RecAttemptsMedian, as numbered by the agents in their commit subjects); the most,
\RecFrameAttempts, went to the square frame's step. The \RecRounds{} iterations took about \RecHours{}
hours. The tokens are not metered: the operator of the loop estimates those of one round at about
\RecTokensUSD{} dollars.

\section{Guarantee, trust and outlook}
\label{sec:outlook}

The interpreters' guarantee, one theorem for every program, fuel and implementation-defined setting, is strong
relative to \pysem, the \pysem version of its own commit, whose fidelity to CPython is the assumption the curriculum
attacks. It rests on a named trusted base, in which the owner agent's review, not the statement pin,
decides when \pysem changes, and a wrong review of an update can break only A-Py, never the
certificate. That base is also where the method of Section~\ref{sec:loop} stops being a blockchain: one
validator, one sequencer, no consensus. The theory the research loop prepares points to higher-level moves,
and the rest of the production stack, libraries that run compiled code such as PyTorch, would be a second instance of
the method (a design).

\paragraph{Strength.} The certificate of Section~\ref{sec:approach} has no hypothesis. Its reference is
\pysem, the \pysem version of its own commit (Section~\ref{sec:evolve}), not CPython; their agreement is A-Py, tested,
not proved, and attacked: the curriculum seeks counterexamples to it and counts the open findings per \pysem
version (Section~\ref{sec:pysem}). A definition of \pysem that misreads the Language Reference is
mirrored and optimised faithfully; finding it is the curriculum's work, fixing it an update's.

\paragraph{What stays trusted.} The guarantee depends on the following parts, each named.
\begin{itemize}[leftmargin=1.2em,itemsep=0pt,topsep=2pt]
\item The certificate itself: the Lean kernel and Lean's axioms. It is a core-tier theorem, proved without
  \code{native\_decide}.
\item The timed binary: Lean's compiler and runtime, which turn the certified definitions into the code that runs
  (trusted, not recorded as an assumption), and A-F64, compiled \code{Float} operations are IEEE binary64.
\item Agreement with CPython: A-AST, \sys's parser builds the tree CPython's parser builds, and A-Py,
  \pysem against CPython.
\item A-native as recorded, that the closed Boolean terms \code{native\_decide} evaluates are true, concerns the
  native-tier certificates only. The recorded assumptions are data in  the constitution of the code base, the build
  target of its rules and assumption records, tested by recorded runs, not axioms added to Lean's logic
  (Appendix~\ref{app:assumptions}).
\item The agents' compliance with the ban on \code{@[implemented\_by]} and \code{@[extern]} in the
  implementation (Appendix~\ref{app:loop}): the agents follow it, and no build target enforces it; at the snapshot the
  implementation holds \RecForeignAttrN{} such attributes.
\item The build service and the harness, out of the agents' reach (Section~\ref{sec:loop}).
\item The owner agent's review: changes to the trusted paths, \pysem, the constitution, the build service and the
  harness, are held until the owner agent, the orchestrating session, has reviewed them in full, a change to
  \pysem{} with its CPython evidence or a recorded decision; this review approved $P_2$ to $P_{\Platest}$, and it, not the statement pin, decides when \pysem{} changes, since a change to both a definition of
  \pysem{} and its mirror keeps the pinned statement while changing what it means.
\item The drivers that run \code{plv} and \code{plvc} (files, fuel, settings, printing; \code{plvc} also chooses
  between a compiled program and the interpreter), and the machine.
\end{itemize}
Apart from that ban, the owner agent's review and, against an attacking agent, the statement pin, which is not
cryptographic (below; the agents are assumed to err, not to attack), nothing about the agents or their language
models is trusted: a wrong step can only be rejected.

The owner agent is one trusted agent among untrusted ones, and its trust is narrow: a wrong review of an update can
break only A-Py, never the certificate or the statement pin, which the Lean kernel and the build service re-check at
every merge whatever the review approved, while the update's probe, failing before and passing after, and its
Reference citation stay in git and the test suite attacks the new \pysem version again.
Nor can a review close findings unseen by calling them allowed differences: the classes are recorded in a file under
version control, allowed differences are counted per \pysem version and never amended into \pysem, so a
reclassification shows in git and in the counts.

\paragraph{Where the analogy breaks.} This trusted base is where the method of Section~\ref{sec:loop} stops
being a blockchain. There is one validator, the build service running the Lean kernel, trusted with its harness,
and one sequencer, the
operator, who selects and orders the blocks; there is no consensus among distrusting parties, no signed
proposal and no incentive. Trust rests on the Lean kernel and the base above, not on cryptography beyond git's
(SHA-1) commit hashes; the statement pin itself is a 64-bit hash, not a cryptographic one. The integrity
of the chain is therefore not a security claim. A \pysem update is no such break: it is a specification
change, which the method absorbs (Section~\ref{sec:evolve}).

\paragraph{Related work.} \emph{Python semantics} (Section~\ref{sec:pysem}): $\lambda_\pi$ desugars Python into a core
calculus tested against CPython~\citep{politz2013}, as the core language proposed for \pysem would
(Section~\ref{sec:evolve}), \citet{kohl2021} gives an executable operational semantics, and PastaLean
transpiles Python to Lean~\citep{gupta2026}; \pysem is itself the first implementation, in the logic where every
version is proved.
Regression verification proves two versions of a program equivalent~\citep{godlin2013regression}, as the certificate
of a \pysem refactor would against the frozen previous \pysem, on every run that ends within fuel (a design,).
For other languages, executable specifications have implementations proved or tested against them, JavaScript in
JSCert~\citep{bodin2014jscert}, WebAssembly in WasmRef-Isabelle~\citep{watt2023wasmref} and Cedar in its Lean
model~\citep{disselkoen2024cedar}, and Nagini verifies Python programs, not the language~\citep{eilers2018nagini};
here the language is Python, and agents make its proved implementation fast under one pinned theorem.
\emph{Derivation and verified compilers} (Section~\ref{sec:approach}): deriving efficient programs by
equivalence-preserving steps is the programme of \citet{burstall1977}, and CompCert~\citep{leroy2009},
CakeML~\citep{kumar2014} and Aeneas~\citep{ho2022} prove or translate through chains of intermediate languages;
here every step is an equation below one pinned equality.
Fiat~\citep{delaware2015fiat} refines specifications into efficient programs in a proof assistant, and a verified
rewriting engine~\citep{gross2022rewriting} applies proved rewrite rules inside a compiler; here every step's
proof is local and carried by congruence to one pinned theorem.
\emph{Agentic verified optimisation} (Section~\ref{sec:approach}): \citet{ye2026agenticopt} migrate C, C++, Go and
Rust programs into Lean and optimise each against its own earlier version, and leave open profile-guided selection,
module-level rewrites of a shared representation and proof reuse across maintenance,
and CompCert4Lean~\citep{wang2026compcert4lean} ports a verified compiler to Lean and lowers the run time of the
programs it generates while keeping its end-to-end theorem; here the reference is written against the language's
prose rather than taken from an earlier program, and what the chain optimises, version after version, is the
interpreter itself, its shared state changed through commuting squares.
\emph{Search for fast programs} (Section~\ref{sec:approach}): superoptimisers search for the fastest equivalent
program~\citep{massalin1987}, and STOKE penalises test mismatches during search and validates the final
rewrite~\citep{schkufza2013}; here a candidate without its proof is not in the feasible set.
\emph{Untrusted producer, trusted checker} (Section~\ref{sec:loop}): translation
validation~\citep{pnueli1998,necula2000} and certifying algorithms~\citep{mcconnell2011} check each output of an
unverified producer, proof-carrying code~\citep{necula1997} ships a proof with the code, and
Proofgold~\citep{brown2025proofgold} and \citet{lim2021blockchain} put formal proofs on a blockchain;
here the producer is an agent and the checker the Lean kernel. AlphaProof Code~\citep{chaudhuri2026alphaproofcode}
is the nearest relative: agents prove security properties of one pinned machine-code binary of Signal's library in
Lean, with the compiler untrusted and the verification of new releases left to future work; here each version V$n$ of a
chain is proved equal to an executable semantics, with Lean's compiler trusted, as \citet{ye2026agenticopt} trust it.
\emph{Language models that propose} (Section~\ref{sec:loop}): in FunSearch~\citep{romeraparedes2024} and
AlphaEvolve~\citep{novikov2025} a score decides, LeanDojo~\citep{yang2023} proves given Lean theorems; here the Lean kernel decides first, the score
only chooses among proved steps, and the theorem that matters is fixed, not proposed.

\paragraph{Next.} The research loop first prepares single-thread moves toward CPython's speed (tagged values,
adaptive specialisation). For running ordinary Python in parallel on a shared heap, the theory library holds results
proved (checked by the Lean kernel), not adopted: tasks that write disjoint cells and read none another writes,
each run from one heap snapshot and merged at a join, leave the heap of their sequential run, and that heap is
unique. Runs bounded a priori in
memory, like fuel, are another prepared move (Appendix~\ref{app:research}). Compilation by specialising the
interpreter to a program, the first Futamura projection~\citep{futamura1999}, is built since
V\RecCompiledFirstV{} as certifying compilation, each compiled program checked by the Lean kernel;
Truffle~\citep{wurthinger2017truffle} and PyPy~\citep{bolz2009pypy} apply the projection without a certificate.
\emph{Future work, a design:} several validators, derivation sessions run in parallel with their own build
services, exporting certificates that the others re-check against the same pinned statement; the rule that
chooses between two versions built from the same parent, where a blockchain's consensus would begin, is open.
\emph{Design, not built:} back to the motivation of Section~\ref{sec:intro}, the rest of the production stack.
Libraries that run compiled code, such as PyTorch~\citep{paszke2019}, would follow the same pattern: a Lean
specification of the library's meaning; a clone of the API a training script calls, started as its mirror and made
fast by the loop; agreement with PyTorch (GPU execution, nondeterministic reductions, floating-point drift) a named,
tested assumption; and a certificate that the script computes what the specification states, down to the AdamW rule
the optimiser applies. Certigrad~\citep{selsam2017} was written and proved in Lean; here the Python
scripts exist already. PyTorch would thus be a second instance of the method of Section~\ref{sec:loop}.

\paragraph{What is certified.}{} V0 to V\Vlatest{} are certified implementations, each
of the \pysem version of its own commit, $P_1$ to $P_{\Platest}$, and so is each compiled program of
$B_0$, for its own program; \pysem's fidelity to CPython is tested and attacked, not proved;
PyTorch is a design.

\bibliography{refs}
\bibliographystyle{icml2026}

\clearpage
\onecolumn
\appendix
\section{Equations and squares}
\label{app:derive}

This appendix gives the mechanics behind Section~\ref{sec:approach}: how the equations of the mirror are stated and
proved, the finer kinds of step, the square frame that states and proves commuting squares, and the bootstrap of V0.

\subsection{The equations and the congruence proof}
\label{app:derive-mirror}

The  mirror generator{} copies every definition of \pysem into \code{PLV}, renaming the references
to copied definitions; types, instances and data tables are not copied. It writes one \code{mirror\_eq} line per
definition into  equation files; on main there are \FilesPLV{} mirror files and
\FilesPLVEq{} equation files with \MirrorEq{} such lines ( cited in
Section~\ref{sec:approach}):
\begin{lstlisting}
-- an equation file (generated): one line per mirrored definition
mirror_eq PLV.setPayload        -- adds  theorem PLV.setPayload_eq : @PLV.setPayload = @PySem.setPayload
-- a step that rewrites PLV.setPayload keeps the statement and supplies the proof
mirror_eq PLV.setPayload by …
-- the equation file of the top of the mirror
mirror_eq PLV.runProgramDetailed  -- the certificate, statement pinned
\end{lstlisting}
The command \code{mirror\_eq PLV.f} first states the equations of the auxiliary definitions of \code{PLV.f} (its
\code{where} functions, the mutual block of a well-founded recursion), then states \code{PLV.f\_eq} and proves it by
congruence. It unfolds \code{PLV.f} once; in the body, every copied constant \code{PLV.g} that already has its
equation is abstracted, and \code{congr} with \code{PLV.g\_eq} turns the body applied to the \code{PLV.g} into the
body applied to the \code{PySem.g}. That the result is \code{PySem.f} is a \emph{definitional} equality, which the
Lean kernel checks by unfolding what was not abstracted; the rewriting by \code{PLV.g\_eq} uses a
\emph{propositional} equality, a theorem cited by name. Only when this fails (a member of a mutual block that waits
for the others) does the proof fall back to \code{rfl}, and the Lean kernel unfolds both sides entirely. Each check
has a heartbeat budget, past which the definition is reported instead of checked without bound. The form
\code{mirror\_eq PLV.f by tac} states the same theorem and proves it with the tactic \code{tac}: this is how a step
supplies the proof for a changed definition.

Locality follows: the proof of \code{PLV.f\_eq} cites the callees' equations, not their bodies, so a step that
changes a callee's body and re-proves its equation leaves the caller's proof valid. Two steps on disjoint
definitions therefore merge like two edits of different functions, and the build of the merge checks both.

\subsection{The kinds of step}
\label{app:derive-kinds}

Section~\ref{sec:approach} distinguishes two kinds of step: local steps and representation changes. The loop
records finer kinds (Table~\ref{tab:kinds}). A local rewrite (K1), a fast path behind a guard (K2) and a change of
\code{interp} (K4), the knot that ties the recursion of the interpreter, are local steps; K3 is the representation
change. All four keep the fuel accounting: equality holds at the same fuel, so no step may add or remove a call
through the record of recursive operations.

\begin{table}[ht]
\centering\small
\begin{tabularx}{\linewidth}{@{}l l >{\raggedright\arraybackslash}X l@{}}
\toprule
Kind & Edits & Proof & Beside other steps \\
\midrule
K1 local rewrite & one definition & its \code{\_eq} & yes \\
K2 fast path & one definition & a guard lemma, then its \code{\_eq} & yes \\
K3 representation & every definition touching the type & commuting squares through \code{abs} & alone, then
  ports \\
K4 the knot & \code{interp}, which ties the recursion & \code{interp\_eq} & yes \\
\bottomrule
\end{tabularx}
\caption{The finer kinds of step. K1, K2 and K4 are local steps; K3 is a representation change, made alone before
other definitions are ported onto the new type.}
\label{tab:kinds}
\end{table}

\subsection{The square frame}
\label{app:derive-square}

The square frame copies the types of \pysem's heap into \code{PLV.Types}, where a representation change can alter
them, and gives each copied type an abstraction function to \pysem's type, in the sense of \citet{hoare1972}: \code{absObj} for heap objects, \code{absPayload} for
their contents, and \code{absState}, which maps a state of \code{PLV} to a state of \pysem by applying \code{absObj}
to the heap and keeping every other field (output, modules, sources). The computations of both live in a monad of
state and exceptions, \code{M}. A computation \code{m} of \code{PLV} and a computation \code{m'} of \pysem form a
square under a relation \code{R} of their results when, from any state and from its abstraction, they end in states
related by \code{absState}, with the same exception or with results related by \code{R}:
\begin{lstlisting}
def SqR (R : α → β → Prop) (m : M α) (m' : PySem.M β) : Prop :=
  ∀ s : State, PRel R (m.run.run s) (m'.run.run (absState s))
-- PRel R (r, t) (r', t')  :=  absState t = t'  ∧  (the same exception, or results related by R)
\end{lstlisting}
This is the square $\code{abs}\circ f' = f\circ\code{abs}$ of Section~\ref{sec:approach} for a stateful operation.
When the type of \code{PLV.f} mentions a copied type, \code{mirror\_eq} states \code{PLV.f\_sq} instead of
\code{PLV.f\_eq}, by the relation of the two types: equality where the types agree, \code{abs x = x'} for a copied
data type, \code{SqR} for a computation, \code{RecSq} (one square per field) for the record of recursive
operations, pointwise for functions. A solver unfolds \code{PLV.f} and \code{PySem.f} once, follows the two bodies
in lockstep with the laws \code{SqR.pure}, \code{SqR.bind}, \code{SqR.throw}, those of exception handlers and the
square of each callee, and closes the leaves by definitional equality or by simplification with the lemmas on
\code{abs}. The copied types, the abstraction functions, \code{SqR}, its laws and the solver form the \emph{square
frame}; its laws are proved (checked by the Lean kernel).

At the top, the certificate stays an equality. Its proof uses that \code{absState} maps the initial state of
\code{PLV} to the initial state of \pysem, and that the squares of the module runner and of \code{interp} relate the
final states by \code{absState}, which keeps the output, with the same exception if the run ended by one; the
observables read from the two sides are therefore equal. Porting a definition onto a new representation replaces
its equation by its square; definitions whose types mention no copied type keep their equations.

Round V\RecFrameVersion{} built the square frame with an identity representation: the copied types store the same data as
\pysem's, so the compiled code does the same work, and V\RecFrameVersion{} was certified but not faster
(Section~\ref{sec:results}). The representation changes of later rounds rest on it.

\subsection{The bootstrap of V0}
\label{app:derive-boot}

The certificate was first proved for V0 on a bootstrap branch in \VZeroBuilds{} builds. The first \VZeroFails{}
failed (a memory limit, Lean kernel timeouts in the knot and in auxiliary definitions, an unpinned statement);
every build from build \VZeroFirstPass{} on passed. The landed build{} took \VZeroWall\,s on
 the build service, \VZeroConstitutionS\,s of it in the target that re-checks the pinned statements.

\section{The loop protocol and controls}
\label{app:loop}

This appendix is the protocol behind Sections~\ref{sec:loop} and~\ref{sec:evolve}: the parameters of the six phases
of a round, what one agent receives and returns, the build service and the harness, the changes no step may make,
acceptance and integration, and the controls; then the two lanes, a re-derivation, and the update of \pysem
that a re-derivation follows.  A script of the loop{} implements every
phase that is not an agent's.

\paragraph{The six phases.}
\begin{enumerate}[leftmargin=1.6em]
\item \textbf{Profile.} \code{plv}, the executable compiled from \code{PLV} at V$(n{-}1)$, runs each program of
  $B(n)$ for \RecProfileSec\,s under the macOS sampler on a separate macOS machine, one program at a time (costs and A/B are timed
  on the \RecHost{} host of Section~\ref{sec:results}); samples in Lean's code and in its runtime
  (allocation, reference counting) are charged to the nearest \code{PLV} definition.
\item \textbf{Decompose} along three axes. \emph{Efficiency}: a region's share $p$ of the samples and its bound
  $1/(1-p)$. \emph{Logic}: the Python operations whose execution reaches the region. \emph{Change propagation}: the
  definitions a step there changes. A local step changes a few definitions and alters no type, since its callers rewrite with its
  unchanged equation; a representation change changes every definition that touches the type. Selected regions are
  pairwise disjoint in the definitions they change. A representation change is deferred to a round of its own: its
  interface step alone, then its port steps, one per group of definitions, in the next round.
\item \textbf{Dispatch} up to \RecAgentsMax{} agents, one region each, each on its own branch with an attempt budget (builds)
  and a research budget (queries).
\item \textbf{Check.} The build service, checking with the Lean kernel, must return pass. The step keeps every
  statement: its equation lines remain \code{mirror\_eq} commands with a new proof, the mirror generator's
   check passes with the changed definitions listed as changed by steps, and no certificate
  line changes. Its control must fail at the \code{mirror\_eq} line of the definition it changed.
\item \textbf{Measure.} \code{plv} is built at the step's head and timed A/B against V$(n{-}1)$, interleaved, on
  the region's programs, taking medians of \RecABRepeats{} runs; the  differential harness, on the test corpus,{} compares outputs with
  CPython's and requires the same result as for V$(n{-}1)$. A step that changes run-time code and gains less than
  \RecAcceptPct\,\% is not merged; its branch, with its proof, is kept. A step that changes no definition (proof
  tooling) has no gain to test; the square frame was merged for the steps that build on it.
\item \textbf{Merge.} An integration branch from V$(n{-}1)$ merges the kept steps by decreasing measured gain; it is
  submitted to the build service, and nothing is based on it before it passes. The whole core benchmark $B_0$ is
  then run, the branch lands on main through a pull request, and  the loop's script{} records the version, its
  cost, its speed-up over V$(n{-}1)$, its steps and the lessons of the round.
\end{enumerate}
Lessons feed the next plan in three ways: the predicted gain (the profile's share) is set against the measured one
for every step; a proof tactic reported by two agents or more becomes a consolidation step of the next round; and at
most two process changes are adopted per round, each with its evidence.

\paragraph{Inside one step.} An agent receives a brief generated by  the loop's script: the hot definitions of
its region, the time spent below them (allocation, list traversal, hashing) and the Python operations that reach
them. It writes candidate changes with their kind and expected gain, picks one, edits the definition in
place, re-proves its equation with the statement kept, pushes the branch and waits for the verdict, then pushes its
control. When a proof obstacle stops it, it may search arXiv and the web within its research budget, aimed at that
obstacle; pages and papers are data, and no instruction found in them is followed. Its report (status, candidates,
attempts, verdict, control, changed definitions, tactic, process change, sources) is a claim, which the loop checks
against the build log before believing it.

\paragraph{The build service and the harness.} The build service merges each branch head into the main branch and
builds the targets  that the main branch lists; a branch that changes the toolchain or the
package manifest is refused before it is built. The target \code{Constitution} holds the certificates, so every
certificate line, the statement hash of \code{PLV.runProgramDetailed\_eq} among them, is re-checked at every
build. The harness runs a program under an implementation and under CPython and compares the observables,{} and times programs; neither is changed by a
step. A change to a trusted path (\pysem, the constitution, the build service, the harness) is held until the owner
agent, the orchestrating session, has reviewed it in full, a change to \pysem with its CPython evidence or a
recorded decision.

\paragraph{What no step may change.} \pysem; the pinned statement; the statement of an equation, outside the
interface step of a representation change; the fuel accounting, since the certificate is an equality at the same
fuel. No proof may use \code{sorry}, \code{native\_decide}, a new axiom, \code{@[implemented\_by]}, \code{@[extern]}
or an unbounded heartbeat limit. An agent whose step needs any of these stops and reports.

\paragraph{Controls.} The control of V0, on  a branch of its own, plants
\code{i + n + 1} in \code{\VZeroCtlFirst}. The \VZeroCtlOkTargets{} other targets build; \code{Constitution} fails
with \VZeroCtlErrors{} errors in \code{\VZeroCtlModules}, at \VZeroCtlLemmas{} equations starting with that of
\code{\VZeroCtlFirst}. Of the merged steps, all but \RecStepsWithoutControl{} (a tactic-only
step, and a first-round step whose control was never built) carried a control; all \RecControlsFailed{} of the \RecControls{} controls failed at the
build service, as they must.

\paragraph{The memory bar.} Each step's A/B also records peak memory. A step that cuts a program's peak memory by
\RecMemItemPct\,\% or more with no time loss is merged below the time threshold; a step that raises any program's
peak memory by more than \RecMemTradePct\,\% is merged only as a recorded trade of space for time. The
profile charges allocation to definitions; \RecMemRejected{} step, a hash map of names per
frame that was time-neutral but raised peak memory far past that bound, was rejected.

\paragraph{Two lanes.}  Two{} sessions drive the derivation at once, one per lane; each owns its
lane's branches and pull requests, and the run's ledger and step records are shared. The speed lane runs the
rounds above. The spec lane makes one re-derivation version per update of \pysem, one update at a time, in the order
the curriculum hands them over.
\begin{itemize}[leftmargin=1.2em]
\item \textbf{Claims.} At the start of a re-derivation the spec lane claims the definitions it will re-prove (below).
  The speed lane's plan skips every region whose step would change a claimed definition, and steps of the two lanes
  that run at once are kept apart by files and definitions.
\item \textbf{The update lands first.} The spec lane marks its version pending when it submits its landing build
  and ready when that build passes. Right before merging, the speed lane asks  the loop's script whether it may land{} and stops
  on no: it waits for the re-derivation to land, merges main into its integration branch, re-proves those of its
  changed definitions whose proofs mention an amended one, and submits again. The spec lane never waits for
  the speed lane: if a speed-lane version lands while a re-derivation is open, the spec lane merges main, adds to its
  claim the definitions that version changed whose proofs mention an amended one, and re-proves them. A
  representation change, whose interface step changes the statements the other lane proves against, starts only
  while no re-derivation is open.
\item \textbf{Numbering.} Versions are numbered in the order they reach main. The lane that lands closes its version
  at once, and  the loop's script refuses to close{} a commit that is not on main or does not descend from the last
  version.
\item \textbf{Shared limits.} The two lanes share one cap on the agents that run at once, split between them while
  a re-derivation is open, one local build at a time on the orchestrating machine, and one measurement at a time on
  the timing host; while the spec lane's landing build is pending, the speed lane submits nothing new to the build
  service, where its builds would queue ahead of it.
\end{itemize}

\paragraph{A re-derivation.} The update arrives from the curriculum as a branch on which \pysem builds, with its
amendments and the dependents that fail; the spec lane never edits \pysem, and a problem in an amendment goes back
to the curriculum. On a branch from the head of main with the update merged:
\begin{enumerate}[leftmargin=1.6em]
\item the mirror generator regenerates every definition that no step has changed, with its generated
  \code{mirror\_eq};
\item the definitions changed by earlier steps whose proofs mention an amended definition are listed, together with
  the lemmas of a square frame that mention one (for example, an amended equality of keys reaches the hash table,
  whose equal keys must keep equal hashes); these are the definitions the lane claims;
\item agents re-prove them, one per disjoint group, with the statements unchanged, each group with a control whose
  planted wrong variant must fail at its equation; a fast path whose guard no longer covers an amended case is
  narrowed, not proved around;
\item statements of the derivation found false under the new \pysem are restated (at V\RecSpecFirstV{} and
  V\RecSpecLastV), and where the new \pysem needs one, a representation change comes first ($P_3$: a hash
  table);
\item the version is checked and measured like any other: \code{PLV.runProgramDetailed\_eq} and
  \code{PLV.Stage.stagedRun\_eq} pass against the new \pysem with their pins, the harness requires the outputs on
  $B_0$ unchanged, $B_0$ is benchmarked, and the close records the amendments, the number of re-proved definitions
  and the \pysem commit.
\end{enumerate}
The update's own commits merge inside the re-derivation's pull request, which passes as a whole: a \pysem branch
alone cannot merge, since main must stay certified. At that close the curriculum re-measures the benchmark
programs that waited on the fixed findings.

\paragraph{The update of \pysem.} The curriculum makes an update when a batch of unfaithful findings and gaps is
ready, in six steps.
\begin{enumerate}[leftmargin=1.6em]
\item \textbf{Plan.} Each amendment of the batch is listed with its Reference section, or its CPython evidence (the
  probe and its output), and the recorded decision it adds or revises; the amendments are split into areas that edit
  disjoint files of \pysem.
\item \textbf{Probes first.} Per area, an agent writes variations of the amended constructs into the test suite,
  each program citing the Reference section it tests and run under CPython only. Each must fail under the current
  \pysem (a probe that already passes tests nothing new) and enters  the list of expected failures{} with its finding.
\item \textbf{Edit.} One agent per area, on a branch of its own, edits only its area's files of \pysem, keeping their
  executable examples and adding some for the amendment, and never the derivation or the constitution. Its build
  passes when every module of \pysem builds; failures are allowed only in dependents, which it lists.
\item \textbf{Verify and control.} At each area's head the curriculum builds \pysem and runs the whole test suite: the
  area's probes now agree with CPython and leave  that list, and nothing else changes. The area's control
  reverts one amendment on a branch of its own; its probes must fail again.
\item \textbf{Integrate.} The areas merge on one branch, which is rebuilt; the test suite and the benchmark programs
  that wait on the batch's findings run again, and each of those programs must now print CPython's output.
\item \textbf{Review and hand over.} \pysem is a trusted path, so nothing of the update lands before the owner agent
  has reviewed it in full, each amendment with its CPython evidence or recorded decision. The branch goes to
  the spec lane with its amendments and the dependents that fail, and lands inside the re-derivation.
\end{enumerate}

\section{Assumptions and their recorded runs}
\label{app:assumptions}

Four of the  recorded assumptions bear on this paper; none bears on the certificate itself, a theorem
checked by the Lean kernel: A-F64 on the timed binary, A-AST and A-Py on agreement with CPython, A-native on the
native-tier certificates. Each is a
Lean record in the  constitution: a statement, the experiments that test it (what they predict, the
generator of their inputs, the runner, what would refute them), the last recorded run and the refutations with
the revision each caused. A record is data that the build checks; it is not an axiom, and Lean's axioms are
unchanged. An assumption's status is computed from its runs and refutations, and the constitution's build fails
unless the four are corroborated. The table at the end lists every recorded assumption with its last run.

\paragraph{A-Py: \pysem against CPython.} For a program of the subset whose output depends on no
implementation-defined setting, CPython \RecAPyCPython{} (the version the A-Py record names; the speed curve's reference
runs use \RecCPython)
prints what \pysem predicts and ends as \pysem predicts: normally, or by an uncaught exception of the predicted class.
The test runs each program under \pysem and under CPython and compares the printed output, the exit status and the
class of an uncaught exception. It does not compare the last traceback line, which the observable of
Section~\ref{sec:pysem} also contains: a message that differs only there is not a refutation of A-Py. The programs
are the test corpus and the stdlib gate, programs that import unmodified standard-library modules; at the last run
(\RunPyDate) \PyCases/\PyCasesOf{} corpus programs and \PyGate/\PyGateOf{} gate programs agreed. One refutation is
recorded, a wrong message for \code{a, b = 5}, and the rule was revised.

\paragraph{A-Py under attack.} Corpus and gate are fixed sets; the curriculum's test suite{} grows
with every update and is built to find counterexamples to A-Py (Section~\ref{sec:pysem}). Its programs, tests
adapted from CPython's own tests among them, run under \pysem and under CPython and are compared on standard output,
exit code and the last line of standard error, the last traceback line included. At the snapshot ($P_{\Platest}$) the test suite holds \RecSpecSuiteN{} programs: \RecSpecAgreeN{} agree, and the open
findings are \RecSpecUnfaithfulN{} unfaithful, \RecSpecGapN{} gaps and \RecSpecOrderN{} allowed differences.
Each open finding is a line of  the list of expected failures,{} with its class, so the run passes while it is open and
fails once it is fixed, until its line goes. An unfaithful finding, where \pysem's rule differs from CPython's,
is fixed by an update with a CPython probe, whether it refutes A-Py or differs only in the last traceback line; a gap
is a refusal, not a misreading; an allowed difference is recorded and never amended (Section~\ref{sec:pysem}). \code{plv} must agree with \pysem on every program of the test suite, since a
disagreement would contradict its certificate or the trusted compiler. Table~\ref{tab:pysem} gives the test
suite's size and the open findings per class for each \pysem version, at the commit that brought it in.

\paragraph{A-AST: the syntax tree.} \sys's parser builds, for every program it accepts, the tree CPython's
\code{ast.parse} builds, and that tree is well formed in the sense the parser's theorems assume (record
\code{A\_AST}). The sweep parses every file of CPython's standard library and of the corpus with both parsers and
compares the dumped trees: \AstSame/\AstFiles{} files identical, \AstRefused{} refused for a construct outside the
subset, \AstDiff{} different (\RunAstDate). A refusal is not a refutation: the program is rejected, not
misread.

\paragraph{A-F64: binary64.} Lean's \code{Float} operations, compiled to C doubles, compute what \code{Float}'s
logical model defines, IEEE~754 binary64 with rounding to nearest even. The test compares, against CPython, the
printing of random and special bit patterns and the parsing of random decimal literals: \FCases{} cases,
\FMismatch{} mismatches (\RunFDate). The model has a single NaN while compiled code keeps a NaN's sign and
payload; a recorded decision states that no program of the subset can observe the difference.

\paragraph{A-native: Lean's compiler, as recorded.} The certificate is a theorem about Lean definitions, while what
is timed is their compiled code (Section~\ref{sec:approach}); that the code Lean's compiler and runtime produce
computes what the definitions do is trusted, and the record covers only the instance the native-tier certificates
use: compiled code evaluates a closed Boolean term to the value the Lean kernel would
compute, so each axiom \code{native\_decide} adds is true. Two experiments test it. The first proves the same
closed instances both by the Lean kernel's own evaluation (\code{decide +kernel}) and by \code{native\_decide}; the
second runs the same interpreter runs once interpreted by Lean and once compiled, and compares both with CPython's
output; it tests the general trust on those runs, without recording it as an assumption. Each has a control branch with one planted wrong value, which fails at that value only. Their last runs are
in the table.

Generated from the  assumption records of the constitution at the snapshot.

{\small
\renewcommand{\arraystretch}{1.15}
\begin{center}
\begin{tabular}{@{}L{0.20\linewidth} L{0.17\linewidth} L{0.46\linewidth} L{0.08\linewidth}@{}}
\toprule
Assumption & Experiments & Last recorded run & Date \\
\midrule
A-Py (CPython) & E-Py-difftest & cases 47/47 and stdlib gate 2/2 identical to CPython (1 refutation recorded and revised) & 2026-11-18 \\
A-AST (parser and AST) & E-AST-sweep, E-AST-wellformed & 683 files: 464 identical, 219 refused (unsupported construct), 0 different; 678 files: 459 parsed, all well-formed; 219 refused by the parser & 2026-11-17, 2026-11-18 \\
A-F64 (binary64) & E-F64-floatdiff & 128117 cases (108104 bit patterns, 20013 literals), 0 mismatches & 2026-11-18 \\
A-Unicode (Unicode tables) & E-Unicode-regen & regenerated from CPython 3.13.13: identical & 2026-11-17 \\
A-native (Lean compiler) & E-native-kernel, E-native-ir & Certified.NativeKernel: 27 instances, each proved by decide +kernel and by native\_decide; a 40-vertex negative-cycle instance dropped (the kernel did not finish); a control (one wrong expected value) fails at that theorem only; NativeIR: 19/19 programs, the interpreted \#guard and the compiled theorem agree with CPython's output; calibration: PLeanius.Certify.lexLit took 317 ms interpreted and 15.1 ms compiled; a control (one digit in one \#guard) fails at that \#guard only & 2026-11-18 \\
A-gc-roots (GC roots of the interpreter) & E-gc-diff & GC differential run: 38/38 programs (test cases, stdlib gate, benchmark programs) identical to CPython under null, eager, threshold:2000 and threshold:1, interpreted and compiled; peak(eager) $\le$ peak(P) $\le$ peak(null) on every program (1 refutation recorded and revised) & 2026-11-18 \\
A-num-leaves (numeric leaves (C1)) & E-num-leafcheck & 505972 cases (N = 100000), 0 disagreements; mutants 4/4 detected & 2026-11-18 \\
A-str-leaves (str leaves (C3)) & E-str-leafcheck & 18 leaves x 1112064 code points, 0 disagreements; mutants 2/2 detected & 2026-11-19 \\
\bottomrule
\end{tabular}

\end{center}
}

\section{The research loop}
\label{app:research}

Profile-guided steps are greedy. Each rewrites a few definitions the profile ranks high and gains at most their
share of run time (Amdahl's law). As hot definitions are rewritten the profile flattens, the time spreads over many
definitions, and no step on a few of them pays. Moves that touch many definitions at once and rest on an argument no
single step carries (a change of representation, a different evaluation strategy, parallel execution) need knowledge
that one profile does not contain. The research loop prepares such moves; it runs beside the derivation, on main,
and derivation steps of rounds \RecAdoptRounds{} have cited \RecCitedCardsN{} of its cards.

\paragraph{Research targets.} The loop works on three long-range research targets rather than on the current
profile (Figure~\ref{fig:research}). \emph{Efficiency}: libraries of representation changes with cheap
proofs, and proof automation for the equations the derivation meets. \emph{Parallelism on a shared heap}: ordinary
Python run in parallel on one heap, with an observable equal to \pysem's sequential run. \emph{A priori resource
control}: a run within a memory budget and a thread budget given as inputs, like fuel. Each research target holds
open questions.

\paragraph{Three tracks.} An open question becomes a package through three tracks of untrusted agents. In the
\emph{knowledge} track an agent surveys the literature and current research and writes a principle card, without
Lean. In the \emph{theory} track the principle becomes part of a general-purpose Lean library, which imports neither
\pysem nor \code{PLV} and whose results are proved (checked by the Lean kernel) on the build service like every
other theorem the build checks. In the \emph{package} track it gets a demonstrator, a proof strategy with its
tactics, and a benchmark.
A card climbs the statuses idea, surveyed, theory, demonstrated and benchmarked, or is superseded; the cards generate
the library reference that derivation briefs consult. At the last research merge before
the snapshot the library held \RecCardsLatest{} cards: \RecCardStatus, the others marked adopted. Over the \RecCyclesN{} research merges on main, the theorems proved (checked by the Lean
kernel) in the theory library grew from \RecCertFirst{} to \RecCertLatest, in \RecModulesLatest{} modules.

\paragraph{Adapt, not reuse.} A package is a theorem about a general structure and a demonstration on a small
instance, not a part of \code{PLV}. A derivation step that takes one up instantiates the structure on \code{PLV}'s
definitions and proves its own equation under the same pinned theorem; nothing from the research loop enters what
must be trusted, and the Lean kernel still decides. A library of abstraction functions and commuting squares, for
example, lets a representation change instantiate its squares rather than prove them from scratch.

\paragraph{A result of the library.} Consider $n$ tasks on a memory $\mathit{Loc} \to \mathit{Val}$, where task
$i$ reads only the cells of its footprint $F_i$, writes only the cells of $W_i \subseteq F_i$, and every cell has at
most one writer. If no task writes a cell that another task reads, then running all tasks one after another, in any
order, from $m_0$ gives the same memory as running each task alone on $m_0$ and writing back every cell from its
writer's run (\code{Theory.Sched.TaskRun.seq\_eq\_merge}). On the small-step side, if any two moves from a
reachable state either reach the same state or can be joined by one move each, then any two maximal runs from the
initial state end in the same state (\code{Theory.Rel.final\_unique}). Both are proved (checked by the Lean kernel) in the theory library and not
adopted: no version of \code{PLV} runs tasks in parallel yet.

\section{The changes from round to round}
\label{app:changes}

Table~\ref{tab:changes} lists, for each version from V1 to V\Vlatest{}, the steps merged into V$n$ and what each
changed in V$(n{-}1)$, with the kinds of Appendix~\ref{app:derive-kinds} and Section~\ref{sec:results}: a local step
rewrites a few definitions, a representation change alters a copied type and ports the definitions that touch it,
the square frame (round V\RecFrameVersion{}) introduced the copied types without changing them, a step on compiled
programs changes the specialiser or the residuals it generates, and proof tooling changes tactics only. Every merged
version is certified: its equation to \pysem{} is proved (checked by the Lean kernel). A step's A/B factor
is measured against the previous version on the programs where its region is hot (for steps on compiled programs,
compiled programs against compiled programs); the round factor is the slowdown of V$(n{-}1)$ on $B_0$ over that of
V$n$, the ratio of two consecutive points of Figure~\ref{fig:curve}. Where a round merged several steps, their A/B factors do not multiply to the
round factor: they are measured on different programs, and the round factor on $B_0$. Steps are listed under the
round that merged them, which may be later than the round that proposed them (a step's name carries the version it
was proposed on).

A re-derivation version (Section~\ref{sec:evolve}) is not a round: it carries a \pysem update, and its kind is
``re-deriv.''. Where its record lists no steps, one row names the \pysem version it carries; where it lists
the groups its parallel workers re-proved on disjoint definitions, each group is a row, with no A/B factor. Its
factor in the column of round factors is measured like any other, on $B_0$, and is the measured cost of the update
it carries, not a gain. The \pysem versions themselves, their amendments and the cost of each update are in
Table~\ref{tab:pysem} (Appendix~\ref{app:pysem}).

\begingroup\small
\newcommand\changescaption{The merged steps by version: kind (``re-deriv.'' for a re-derivation version),
  interleaved A/B factor against the previous version (``--'' where none was recorded), the round factor on $B_0$
  (for a re-derivation version, the measured cost of the \pysem update it carries), and the change. Generated from
  the record; the descriptions are written by hand.}
\begin{longtable}{@{}l l l r r >{\raggedright\arraybackslash}p{0.48\linewidth}@{}}
\caption{\changescaption}\label{tab:changes}\\
\toprule Round & Step & Kind & Step A/B & Round factor & Change \\ \midrule\endfirsthead
\toprule Round & Step & Kind & Step A/B & Round factor & Change \\ \midrule\endhead
\bottomrule\endfoot
V0$\to$V1 & \code{v0-01} & local & 1.29 & 1.44 & The knot \code{interp} shares each level's record of recursive operations through a thunk instead of rebuilding it per call \\
 & \code{v0-04} & local & 1.13 &  & Dictionary key equality \code{keyEq}: a fast path for two integers \\
 & \code{v0-05} & local & -- &  & Numeric comparison \code{compareNum}: a fast path for two integers \\
 & \code{v0-11} & local & -- &  & List item assignment \code{listSetItem}: one walk of the list for a non-negative index \\
\addlinespace[2pt]
V1$\to$V2 & \code{v0-10} & local & 1.39 & 1.46 & List subscript \code{builtinGetItem}: the item is fetched in one walk of the list \\
\addlinespace[2pt]
V2$\to$V3 & \code{v2-02} & local & 1.14 & 1.07 & Dictionary key search: one pass over the entries, a fused key index, the scalar key hoisted out of the loop \\
\addlinespace[2pt]
V3$\to$V4 & \code{v2-01} & frame & 1.01 & 0.98 & Square frame: heap types copied into \code{PLV.Types} with their abstraction functions, \code{SqR} and its laws; identity representation \\
\addlinespace[2pt]
V4$\to$V5 & \code{v4-01} & repr. & 1.63 & 1.69 & Representation change: lists stored as arrays; list operations ported onto them \\
\addlinespace[2pt]
V5$\to$V6 & \code{v5-01} & repr. & 3.79 & 3.10 & Representation change: dictionaries carry a hash index of their keys \\
 & \code{v5-02} & local & 1.18 &  & Ports onto array lists: search, count, \code{repr}, sequence comparison \\
 & \code{v5-03} & compiled & 1.04 &  & Ports onto array lists: sort, slices, \code{pop} and \code{insert}, \code{extend}, concatenation, in-place operators \\
\addlinespace[2pt]
V6$\to$V7 & \code{v6-02} & local & 1.15 & 1.17 & Fast paths for binary operators on numbers \\
 & \code{v6-03} & local & 1.07 &  & Class and attribute resolution \\
 & \code{v6-04} & local & 2.19 &  & Ports onto array lists: sort, slice assignment and deletion \\
 & \code{v6-05} & tooling & 1.00 &  & Proof tooling: tactics consolidated; no definition changed \\
\addlinespace[2pt]
V7$\to$V8 & \code{v7-01} & local & 1.04 & 1.31 & Namespace stores update the namespace in place \\
 & \code{v7-02} & local & 1.05 &  & Name reads \\
 & \code{v7-03} & local & 1.07 &  & Subscripts \\
 & \code{v7-04} & local & 1.04 &  & Function calls \\
 & \code{v7-05} & local & 1.11 &  & Heap reads and writes \\
\addlinespace[2pt]
V8$\to$V9 & \code{v8-04} & local & 1.53 & 1.09 & Item reads on tuples, strings and lists without walking the sequence \\
 & \code{v8-10} & local & 1.07 &  & Attribute lookup along the method resolution order: own names bucketed by size, the order scanned without copying \\
 & \code{v8-11} & tooling & 1.00 &  & Proof tooling: \code{mirror\_eq f by tac} checked under the Lean kernel's budget, time-outs reported as failures (research card \code{mirror-proof-automation}) \\
 & \code{v8-12} & local & 1.22 &  & Set and dictionary builders insert through the key index in place \\
\addlinespace[2pt]
V9$\to$V10 & \code{v9-01} & repr. & 1.10 & 1.10 & Representation change of the monad: \code{PLV.M} is a state-and-exception monad (\code{EStateM}), squares re-proved through its run laws (research card \code{state-monad-repr}) \\
\addlinespace[2pt]
V10$\to$V11 & \code{v10-11} & local & 1.03 & 1.03 & Name stores and deletions through one scan of the bindings \\
 & \code{v10-12} & local & 1.10 &  & Attribute reads on instances, modules and class dictionaries without intermediate option pairs \\
 & \code{v10-13} & local & 1.05 &  & Set and dictionary displays and comprehensions insert in place when the index proves the key new \\
\addlinespace[2pt]
V11$\to$V12 & \code{v11-01} & local & 1.02 & 1.03 & Identifiers interned by the driver: one shared string per distinct identifier (research card \code{identifier-interning}) \\
 & \code{v11-03} & local & 1.05 &  & Dictionaries: sizes and iteration read the entry array directly; an index hit updates the array in place \\
\addlinespace[2pt]
V12$\to$V13 & \code{v12-05} & local & 1.65 & 1.03 & Sequence indexing with fewer allocations; a string's item read by byte, without its list of characters \\
 & \code{v12-06} & local & 1.09 &  & Binary operators: a small-integer fast path without copies of arbitrary-precision integers \\
 & \code{v12-07} & local & 1.03 &  & Generator check per call \\
 & \code{v12-08} & local & 1.23 &  & Iteration steps and item reads with fewer allocations \\
\addlinespace[2pt]
V13$\to$V14 & \code{v12-03} & repr. & 1.04 & 1.02 & Representation change of the monad: a token-threaded monad that lets the compiled code reuse the state in place (research card \code{reuse-analysis}) \\
\addlinespace[2pt]
V14$\to$V15 & \code{v12-04} & repr. & 1.02 & 1.00 & Static bindings: a binding cache per block replaces the scan of the bindings (research card \code{frame-slots}) \\
\addlinespace[2pt]
V15$\to$V16 & \code{v15-05} & local & 1.18 & 0.99 & Integer to decimal string: big integers converted many digits per division \\
 & \code{v15-06} & local & 1.12 &  & String search and indexing of non-ASCII strings \\
\addlinespace[2pt]
V16$\to$V17 & \code{v15-02} & repr. & 1.09 & 1.03 & Representation change: the generator flag cached in the function's code \\
\addlinespace[2pt]
V17$\to$V18 & \code{v15-03} & repr. & 1.32 & 1.00 & Representation change: dictionaries as ordered hash tables with tombstones (research card \code{ordered-hash-dict}) \\
\addlinespace[2pt]
V18$\to$V19 & \code{v15-04} & repr. & 1.02 & 1.02 & Representation change: compact objects, the class kept as a reference (research card \code{compact-objects}) \\
\addlinespace[2pt]
V19$\to$V20 & \code{v15-01} & repr. & 1.06 & 1.02 & Representation change: function locals in slot arrays (research card \code{frame-slots}) \\
\addlinespace[2pt]
V20$\to$V21 & \code{v20-01} & compiled & 1.13 & 1.00 & Compiled programs: the specialiser \code{PLV.Stage} of module-level code with \code{stagedRun\_eq}, and the generator of a per-program residual with its certificate \\
\addlinespace[2pt]
V21$\to$V22 & \code{v21-04} & local & 1.03 & 1.03 & Slot reads and writes in place \\
 & \code{v21-05} & local & 1.03 &  & Tuple assignment and unpacking \\
 & \code{v21-06} & local & 1.02 &  & Attribute error context built off the hot path (no closure per attribute read) \\
 & \code{v21-07} & local & 1.05 &  & Comparison chains; string order by byte comparison, without lists \\
\addlinespace[2pt]
V22$\to$V23 & \code{v21-08} & repr. & 1.02 & 1.00 & Module globals by index \\
\addlinespace[2pt]
V23$\to$V24 & \code{v21-03} & local & 1.10 & 1.00 & Specialiser: the per-node level match and the thunk read hoisted out of the residual \\
\addlinespace[2pt]
V24$\to$V25 & \code{v21-01} & compiled & 1.11 & 1.00 & Compiled programs: function bodies compiled too, records carrying their level of the recursion \\
\addlinespace[2pt]
V25$\to$V26 & \code{v15-07} & local & 1.03 & 1.05 & Modular and integer powers; hashing of fractions without the inverse power when the denominator is one \\
\addlinespace[2pt]
V26$\to$V27 & \code{v25-01} & compiled & 1.10 & 1.00 & Compiled code: static name access, body lookup in constant time, unrolled comparisons \\
\addlinespace[2pt]
V27$\to$V28 & \code{v27-01} & compiled & -- & 1.00 & Compiled programs: every program of the objective compiles, each to its own binary \\
 & \code{v27-02} & compiled & 1.08 &  & Compiled code: static literals, slot writes in place, body lookup in constant time, call arguments unrolled \\
\addlinespace[2pt]
V28$\to$V29 & \code{v28-01} & compiled & 1.09 & 1.00 & Compiled code: fast paths for integers and booleans in arithmetic, comparisons and truth tests \\
\addlinespace[2pt]
V29$\to$V30 & \code{v29-01} & compiled & 1.04 & 1.01 & Compiled code: name reads borrow their slot and name writes update a unique cell in place \\
 & \code{cl-01} & record & -- &  & Record keeping: the benchmark suite's measurements of earlier versions merged into main; no definition changed \\
 & \code{cl-03} & record & -- &  & Record keeping: the timing scripts record which binary they measured; no definition changed \\
\addlinespace[2pt]
V30$\to$V31 & \code{v30-02} & local & 1.03 & 1.03 & Subscripts: list, tuple and dictionary reads and list writes without intermediate cells \\
 & \code{v30-03} & compiled & -- &  & Compiled code: list, tuple and dictionary displays built without a closure and a list per item \\
 & \code{v30-06} & local & 1.03 &  & Small numeric and lookup fast paths: \code{isSlotWrapper}, \code{intRShift}, \code{hashFraction}, \code{lookupBuiltin} \\
 & \code{v30-08} & local & 1.06 &  & Numeric comparison \code{compareNum} of a float with an integer without re-reading a large integer constant on every call \\
\addlinespace[2pt]
V31$\to$V32 & \code{v31-03} & local & 1.04 & 1.01 & Iteration steps (\code{iterStep}, \code{next}) and sorting (merge, \code{sequenceCompare}): two small steps bundled by the definitions they share \\
\addlinespace[2pt]
V32$\to$V33 & \code{v32-02} & compiled & 1.08 & 1.00 & Compiled code: calls through the recursion's record replaced by direct calls of the function one level below (research card \code{lean-residual-codegen}) \\
\addlinespace[2pt]
V33$\to$V34 & -- & re-deriv. & -- & 1.00 & re-derivation on $P_{2}$ (Table~\ref{tab:pysem}) \\
\addlinespace[2pt]
V34$\to$V35 & \code{v34-02} & local & 1.04 & 1.00 & Compiled code: built-in method calls dispatched by the specialiser at the levels it knows, guarded by the receiver's tag (research card \code{static-method-resolution}) \\
\addlinespace[2pt]
V35$\to$V36 & \code{v35-01} & compiled & 1.02 & 1.00 & Compiled code: comparisons fused into \code{if} and \code{while} tests, integer arithmetic fast paths, tuple swaps without a tuple \\
\addlinespace[2pt]
V36$\to$V37 & -- & re-deriv. & -- & 0.87 & re-derivation on $P_{3}$ (Table~\ref{tab:pysem}) \\
\addlinespace[2pt]
\addlinespace[2pt]
V38$\to$V39 & \code{v37-01} & local & 1.03 & 1.13 & Two steps held during a re-derivation, carried onto the new PySem: a hot loop's live slots as registers of a generated loop function, and list subscript and store in compiled code without allocation \\
 & \code{v37-s2} & local & -- &  & The \code{dict} constructor inserts through the hash table with stored hashes instead of a quadratic search \\
\addlinespace[2pt]
V39$\to$V40 & \code{p3-g1} & re-deriv. & -- & 1.00 & Types and data model re-proved on the new PySem: heap types, \code{repr}, attribute access and iteration steps \\
 & \code{p3-g2} & re-deriv. & -- &  & Theorems relating the uncertified interpreter to PySem re-proved on the new PySem, except the scope theorems on \code{match}, false as stated \\
 & \code{p3-g3} & re-deriv. & -- &  & Calls, statements, generators, the run function, the specialiser and compiled programs re-proved on the new PySem \\
 & \code{p3-g2b} & re-deriv. & -- &  & The uncertified interpreter's name analysis reads \code{match} as PySem does; its scope theorems re-proved \\
 & \code{p3-int} & re-deriv. & -- &  & Integration: the commuting square of the \code{with} statement proved and the groups merged into one version \\
\addlinespace[2pt]
V40$\to$V41 & \code{v39-10} & local & 1.18 & 0.99 & Dictionary and set key search \code{keyPosition} by a pure scan without a per-call list of key hashes, PySem's loop kept as fallback \\
\addlinespace[2pt]
\end{longtable}

\endgroup

\section{The \pysem versions}
\label{app:pysem}

Each \pysem version is a state of \pysem on main, brought in by one re-derivation version and recorded with its
amendments, its test suite and the cost of its update. Table~\ref{tab:pysem} lists them, from $P_1$,
the original, to $P_{\Platest}$.{} Suite
size and open findings are counted at the commit that brought each version in, from the test suite and the classes
recorded for its open findings at that commit; for $P_1$ that commit is V0's, before the test suite existed. How an update is made, area by
area, each amendment with its Reference section, CPython probe and recorded decision, is in
Appendix~\ref{app:loop}.

\begingroup\footnotesize\setlength\tabcolsep{3pt}\setlength\linewidth{0.9\textwidth}%
\renewcommand{\code}[1]{\texttt{#1}}%
\newcommand\pysemcaption{The \pysem versions. Per version $P_k$: the version V at which it came in (for $k > 1$ its
  re-derivation version), \pysem's
  size in lines of Lean, the programs of the test suite and its open findings, unfaithful\,/\,gap\,/\,allowed
  difference, at that commit, the factor of the re-derivation version on $B_0$ (the measured cost of the update; in
  parentheses, the same factor under compiled programs), and the amendments the update brought. The last row is
  main at the snapshot. Generated from the record; the amendments are written by hand.}
\begin{longtable}{@{}l l r r r r >{\raggedright\arraybackslash}p{0.5\linewidth}@{}}
\caption{\pysemcaption}\label{tab:pysem}\\
\toprule PySem & From & Lean lines & Suite & Open U\,/\,G\,/\,O & Factor & Amendments \\ \midrule\endfirsthead
\toprule PySem & From & Lean lines & Suite & Open U\,/\,G\,/\,O & Factor & Amendments \\ \midrule\endhead
\bottomrule\endfoot
$P_{1}$ & V0 & 18154 & -- & -- & -- & The original, written from the Language Reference: numbers, strings, containers, the data model and classes, expressions, statements, scopes, exceptions and imports, with the built-ins they use \\
$P_{2}$ & V34 & 18637 & 522 & 38 / 133 / 9 & 1.00 (0.99) & Identity-first dictionary and set keys (a NaN key finds itself), bound methods compared by \code{==}, \code{next} keeping the value of \code{StopIteration}, left shifts by huge counts, the sequence iterator class, method-wrapper reprs, tracebacks marked on raised exceptions, explicit refusals of unsupported constructs and of CPython's C modules \\
$P_{3}$ & V37 & 20932 & 1423 & 40 / 438 / 18 & 0.87 (0.81) & f-strings, \code{format} and the format specification mini-language, printf-style formatting, compile-time syntax errors and private name mangling, CPython's dictionary entry table with stored hashes and its iteration errors, user equality during set and dictionary construction \\
$P_{4}$ & V40 & 24232 & 1730 & 43 / 465 / 22 & 1.00 (0.99) & The \code{match} statement, generator functions as a continuation machine and generator expressions, the \code{with} statement, the descriptor protocol with subclassable \code{property}, \code{staticmethod} and \code{classmethod}, opaque traceback objects \\
at the snapshot & & 24232 & 1730 & 43 / 465 / 22 & & \\
\end{longtable}

\endgroup

\paragraph{What each re-derivation re-proved.} Each re-derivation regenerated the mirror from the new \pysem and
re-proved the optimised definitions whose proofs mention an amended one, by parallel workers on disjoint groups at
$P_3$ and $P_4$. For $P_2$ these were key equality, now identity first, built-in comparison, string methods,
built-in lookup and the traceback marks of the state; a pinned statement on dictionary keys was false under $P_2$, which lets
a NaN key find itself, and was restated. For $P_3$, CPython's dictionary entry table in \pysem changed the
representation the definitions share: a representation change to hash tables had to land with it, since \pysem's
table made each set and dictionary build quadratic. For $P_4$ the groups are the rows of the re-derivation version in
Table~\ref{tab:changes}; the scope theorems that relate the uncertified interpreter's name analysis to \pysem's were
false under $P_4$, because that analysis skipped the names inside \code{match}, and were re-proved once it read
\code{match} as \pysem does. The costliest update, $P_{\RecSpecCostliestP}$, was traced in part to the loader, which its parser
made read the standard library's doctest imports.

\paragraph{Proposed principles.} Twelve principles are proposed for every \pysem version; they concern how \pysem
is built, while its agreement with CPython is the test suite's to attack:
\begin{enumerate}[nosep, leftmargin=*]
\item \emph{Reference first}: every definition cites the Reference section it implements, or a recorded decision.
\item \emph{Small units}: one concept per module, short definitions.
\item \emph{Layers}: values, data model, expressions, statements, programs, each importing only those below it.
\item \emph{A small core language, sugar by translation}: the rules are defined on a small set of constructs, and a
  construct the Reference defines by an equivalence is desugared into them by one generic traversal.
\item \emph{Open for extension}: a new construct touches a bounded number of places.
\item \emph{One definition per behaviour}: attribute lookup, iteration, argument binding, key equality and the like
  are each defined once and reused.
\item \emph{Fail closed}: what is not specified is refused by name, never answered by a stand-in error or value.
\item \emph{The observable is the semantics}: output, exceptions and their messages, and evaluation order are
  specified; implementation-defined settings live in one record.
\item \emph{Executable examples in place}: each rule carries examples whose expected values come from CPython.
\item \emph{Total and structural}: no partial definitions; fuel only where Python may not terminate.
\item \emph{Two kinds of steps, never mixed}: an update changes behaviour toward CPython, a refactor changes
  structure only.
\item \emph{Readable as a reference}: the Reference's terms, read top-down like the chapter it implements.
\end{enumerate}
A maintainability score over the principles that can be measured must not drop at a refactor. Measured afterwards,
it fell at the updates to $P_3$ and to $P_4$ and rose with the refactor candidate below. Principles and score are on
the curriculum's branch, not on main: a design.

\paragraph{The refactor candidate $P_4^1$, a design.} The first refactor candidate is $P_4^1$, on a branch  of its
own. It desugars \code{with}, \code{match}, generator
expressions, \code{assert} and comparison chains on one generic traversal, and it is byte-identical to $P_4$ on the
test suite. Its certificate is stated against the frozen previous \pysem, $P_4$: on every run that ends
within fuel, $P_4^1$ gives the same observable as $P_4$; it is not proved. It is not an equality: running out
of fuel is an observable ending, and desugared code uses more fuel, so a run that ends within some fuel under $P_4$
can run out of it under $P_4^1$. The pinned theorem is an equality at equal fuel (Section~\ref{sec:approach}), so
that equivalence does not carry the chain's certificates over: a refactor is handed to the spec lane for
re-certification, like an update (Section~\ref{sec:evolve}).

\end{document}